\documentclass[twoside,letterpaper]{article}
\usepackage[preprint]{aistats2027}
\usepackage[T1]{fontenc}
\usepackage{amsmath,amssymb,amsthm,booktabs,graphicx,array,longtable,placeins,microtype}
\usepackage{algorithm,algpseudocode}
\usepackage[round]{natbib}
\usepackage{xcolor}
\usepackage{hyperref,url,xurl}
\hypersetup{hidelinks,pdfauthor={Anurup Naskar, Pritthijit Nath, Paramita Koley, Niloy Ganguly},pdftitle={KQS: Kernel Quantile-Coordinate Scenario Laws for Long-Horizon Forecasting}}
\newtheorem{proposition}{Proposition}
\newcommand{\Klaw}{\mathsf Q}
\newcommand{\E}{\mathbb E}
\newcommand{\R}{\mathbb R}
\newcommand{\med}{\operatorname{med}}
\renewcommand{\bibsection}{\section*{References}}
\begin{document}
\runningtitle{KQS: Kernel Quantile-Coordinate Scenario Laws for Long-Horizon Forecasting}
\runningauthor{Anurup Naskar, Pritthijit Nath, Paramita Koley, Niloy Ganguly}
\twocolumn[
\aistatstitle{KQS: Kernel Quantile-Coordinate Scenario Laws for Long-Horizon Forecasting}
\aistatsauthor{Anurup Naskar$^{1}$ \quad Pritthijit Nath$^{2}$ \quad Paramita Koley$^{3,4,5}$ \quad Niloy Ganguly$^{4}$}
\aistatsaddress{%
\small $^{1}$Courant Institute of Mathematical Sciences (CIMS), New York University \\
\small $^{2}$Department of Applied Mathematics and Theoretical Physics, University of Cambridge \\
\small $^{3}$International Institute of Information Technology, Bhubaneswar (iiit-bh.ac.in) \\
\small $^{4}$Indian Institute of Technology Kharagpur (iitkgp.ac.in) \\
\small $^{5}$Indian Statistical Institute (isical.ac.in)}
]

\begin{abstract}
{\color{black}Lead-wise quantiles describe plausible values at each future time without specifying which values occur together. We developed Kernel--Quantile Scenarios (KQS) to learn 64 weighted paths through a frozen forecaster's quantile field while preserving its median exactly. At 720 steps, KQS gained 0.869 Energy skill points over a matched Gaussian decoder using the same quantile map, a 0.862\% mean within-dataset loss reduction. The Energy difference against the full-quantile numerical decoder remained unresolved. To isolate temporal ordering, we held the lead-wise values and masses fixed. KQS then improved Energy by 3.580 points and Variogram by 5.469 over persistent ranks. On a shared carrier grid, KQS also improved Variogram over learned Gaussian ordering on all eight datasets in the primary panel, while the Energy difference was unresolved. Together, these experiments showed that fitted values and temporal ordering each contribute to compact joint forecasts and provided a basis for testing forecasts of long-horizon path events.\par}
\end{abstract}

\section{Introduction}

{\color{black}Time-series foundation models can predict distributions of plausible values at individual leads \citep{das_decoder_2024,woo_unified_2024}. Those distributions do not determine a future maximum or a one-step change, which depend on how the values occur together. Wind-power planning is one setting where this distinction matters because decisions can depend on the whole trajectory \citep{pinson_scenarios_2009}.\par}

{\color{black}\noindent\textbf{Forecast target.} Given a univariate history $\eta$, we seek the joint conditional law (probability distribution over complete futures) $P(Y_{1:H}\mid\eta)$ of the next $H$ observations, $Y_{1:H}=(Y_1,\ldots,Y_H)\in\R^H$. In a two-lead example, one forecast puts equal mass on $(10,10)$ and $(20,20)$ and another on $(10,20)$ and $(20,10)$. Both give 10 and 20 probability $1/2$ at each lead. Yet $Y_2\ne Y_1$ has probability zero in the first forecast and one in the second. Even correct marginals need not imply realistic dependence \citep{schefzik_ensemble_2013}.\par}

{\color{black}In this study, we investigated whether a frozen forecaster could supply the numerical scale while a small conditional model learned how to connect values through time. Kernel--Quantile Scenarios (KQS) uses the quantiles of a frozen Time Series Foundation Model (TimesFM) as a map from percentiles to forecast values at each lead~\citep{google_timesfm_2025}. The head predicts complete latent paths and converts each path's position in the ensemble into a smooth percentile rank. Applying the carrier map gives the numerical paths, and a common shift at each lead makes their weighted median equal to the carrier median. The result is a probability law over 64 complete futures.\par}

{\color{black}This separation lets a scenario stay at the same percentile even as its numerical value changes sharply. The carrier accounts for the changing value at that percentile, leaving the head to learn when each scenario moves relative to the others.\par}

{\color{black}Our evaluation separates fitted values, temporal ordering and system-level performance. We compare fitted laws and swap numerical values at fixed ordering (Section~\ref{sec:representation-results}), then vary the ordering with identical marginals (Section~\ref{sec:fixed-marginal-results}). Finally, we compare complete forecasting systems, including TimePrism (Section~\ref{sec:system-results}).\par}
\section{Related Work}
\label{sec:related}

{\color{black}\noindent\textbf{Sampling from a joint model.} Toto 1.0 produced trajectories by drawing future patches autoregressively, with each patch conditioning the next draw \citep{datadog_sampler_2025}. Lead-wise marginals do not supply these conditional distributions. TACTiS-2 instead modelled dependence separately from the marginals using an attentional copula \citep{ashok_tactis_2024}. We evaluated Toto's native samples and a TACTiS-2 adapter that uses sampled ranks to arrange TimesFM values (Appendix~\ref{app:external}). Multivariate quantile functions provide another route to joint forecasts \citep{kan_multivariate_2022}.\par}

{\color{black}\noindent\textbf{Coupling frozen marginals.} Ensemble copula coupling inherited an ensemble's ranks \citep{schefzik_ensemble_2013}. Other approaches estimated dependence from forecast errors \citep{pinson_scenarios_2009} or fitted conditional copulas \citep{wen_copula_2019,drouin_tactis_2022}. Like KQS, \citet{baron_correlated_2025} mapped percentile paths through frozen quantiles. They obtained those paths by applying the normal cumulative distribution function to correlated Gaussian draws. Their history-based rule estimated lag-one correlation, and their learned variants fitted covariance parameters using a sampled Variogram loss. KQS instead derives each path's percentiles from its smooth ranks within the predicted ensemble. It fits the paths and their masses directly using finite-law Energy \citep{gneiting_strictly_2007} and marginal losses.\par}

{\color{black}\noindent\textbf{Predicting finite scenarios.} TimeMCL \citep{cortes_winner_2025} predicted multiple numerical trajectories, and TimePrism \citep{dai_scenarios_2026} assigned explicit probability masses to its predicted trajectories. KQS shares TimePrism's finite weighted output and one-pass generation, but its head specifies trajectories as relative ranks in percentile coordinates. The frozen carrier then maps those ranks into forecast units.\par}

{\color{black}\noindent\textbf{Smooth ranks.} Pairwise logistic comparisons have been used to approximate ranks \citep{qin_general_2010}, alongside other differentiable ranking methods \citep{blondel_sorting_2020,cuturi_ranking_2019}. Here a weighted comparison assigns each scenario a percentile relative to the ensemble. Its weighted mean is exactly $1/2$ (Proposition~\ref{prop:centre}).\par}

\section{Quantile-Coordinate Scenario Laws}
\label{sec:method}

\subsection{Forecast Object and Carrier Map}
\label{sec:method-forecast-object-and-carrier-map}

{\color{black}Let $H$ be the forecast horizon in future observations, and let $t\in\{1,\ldots,H\}$ index a lead. The input $x$ contains the observed history $\eta$ and the nine frozen carrier trajectories $q_{j/10,t}(x)$ for $j=1,\ldots,9$. At each lead we repair crossing quantiles with a median-preserving monotone envelope, giving repaired values $a_{j,t}$. Piecewise linear interpolation between these values and linear continuation of the endpoint segments define the non-decreasing map $A_t(u;x)$ on $[0,1]$. Because the repair preserves the carrier median $m_t=q_{0.5,t}$, we have $A_t(1/2;x)=m_t(x)$. For each input, this map stays fixed while we fit the head.\par}

We construct a law with $K$ weighted scenarios, using $K=64$ in all reported experiments. A small conditional network determines each scenario's shape over the forecast horizon and its probability mass by producing temporal coefficients $\alpha_{ik}(x)$ and mass logits $\ell_i(x)$. With eight learned temporal factors $\psi_k$, the latent paths $r_i(t;x)$ and weights $w_i(x)$ are
\begin{align}
r_i(t;x)&=\frac{1}{\sqrt{8}}\sum_{k=1}^{8}\alpha_{ik}(x)\psi_k(t),\nonumber\\
w_i(x)&=\frac{\exp\{\tfrac12\tanh\ell_i(x)\}}
{\sum_{j=1}^{K}\exp\{\tfrac12\tanh\ell_j(x)\}}.
\label{eq:latent}
\end{align}
{\color{black}The positive weights $w_i(x)$ sum to one and stay constant across leads because each is the probability of a complete path. The temporal factors $\psi_k$ define the shapes the head can combine. Each factor is a learned combination of fixed dictionary functions.\par}
\begin{equation}
\psi_k(t)=\sum_{b=1}^{22}M_{kb}B_b(t),\qquad M\in\R^{8\times22}.
\label{eq:temporal-factors}
\end{equation}
{\color{black}At $\xi_t=(t-\tfrac12)/H$, the eight global shapes are $\cos(\pi k\xi_t)$ for $k=0,\ldots,7$. Fourteen local shapes are $\sin^2(\pi\,\mathrm{clip}(a\xi_t-j,0,1))$ for $a\in\{2,4,8\}$ and $j=0,\ldots,a-1$. Dividing each shape by its root-mean-square value, floored at $10^{-6}$, gives the dictionary functions $B_b$. The global shapes span the horizon, while the local shapes let paths vary over shorter intervals. Separately, the bounded logits in Eq.~\eqref{eq:latent} give $\max_i w_i/\min_i w_i< e$ for finite logits.\par}

\begin{figure*}[t]
\centering
\includegraphics[width=\textwidth]{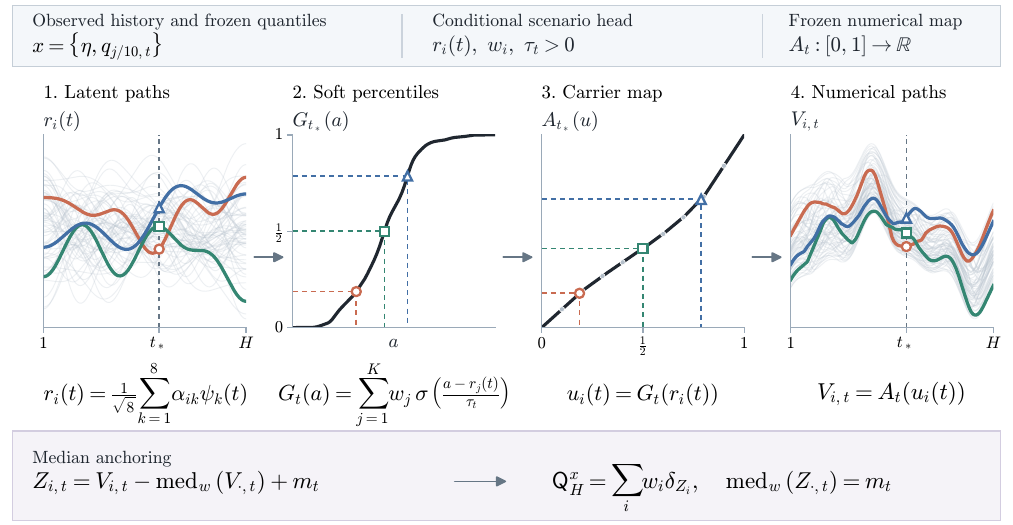}
\caption{The KQS construction, illustrated with a synthetic 64-scenario ensemble. The same three scenarios retain their colours and markers across the latent paths, the logistic cumulative distribution function (CDF), the carrier map at lead $t_*$, and the mapped numerical paths. Grey knots in the carrier panel mark the nine frozen quantile anchors. Here, $\eta$ denotes the observed history in the conditioning input $x$. The frozen carrier supplies $A_t$, while the learned head supplies latent paths, weights and smoothing scales. A final translation anchors the weighted median, yielding a finite probability law over complete paths. Line thickness highlights scenarios and does not encode probability.}
\label{fig:method}
\end{figure*}

\subsection{Ensemble-Relative Coordinates}

{\color{black}The latent paths have no forecast units. At each lead we turn their relative positions into percentiles using the weighted logistic mixture $G_t(a;x)$ and coordinate $u_i(t;x)$.\par}
\begin{align}
G_t(a;x)&=\sum_{j=1}^{K}w_j(x)\sigma\!\left(\frac{a-r_j(t;x)}{\tau_t(x)}\right),\nonumber\\
u_i(t;x)&=G_t(r_i(t;x);x),
\label{eq:kernel}
\end{align}
{\color{black}Here $\sigma(v)=(1+e^{-v})^{-1}$ measures how far scenario $i$ lies above scenario $j$ relative to $\tau_t>0$. The sigmoid equals one half at a tie. Averaging the comparisons with weights $w_j$ gives a smooth percentile rank, with a smaller $\tau_t$ making ranks change more sharply near crossings (Figure~\ref{fig:method}).\par}

{\color{black}To adapt $\tau_t$ to the latent spread and forecast lead, we multiply the regularised weighted latent standard deviation by a learned factor $b_t$. With weighted mean $\bar r_t=\sum_jw_jr_j(t)$ and normalised lead $\xi_t=(t-\tfrac12)/H$, the scale is}
\begin{align}
\tau_t&=b_t\left(\sum_jw_j(r_j(t)-\bar r_t)^2+10^{-6}\right)^{1/2},\nonumber\\
\color{black}h_t&=\sum_{k=0}^{3}\beta_k(x)\cos(\pi k\xi_t),\nonumber\\
\color{black}g_t&=\exp\!\left[(\log4)\tanh(h_t/2)\right],\qquad b_t=0.08g_t.
\label{eq:bandwidth}
\end{align}
{\color{black}The same head predicts the four coefficients $\beta_k$, whose cosine expansion varies the gain $g_t$ across leads. Scaling the gain by 0.08 gives $b_t$, initially 0.08 and bounded by 0.02 and 0.32. The $10^{-6}$ variance safeguard keeps $\tau_t$ positive when all latent values coincide at a lead.\par}

\subsection{Numerical Output and Median Anchoring}

{\color{black}The carrier map turns each percentile into a numerical value $V_{i,t}=A_t(u_i(t);x)$. At a given lead, the values and their masses form a scalar distribution. We anchor this distribution by comparing its median with the carrier median. Under the lower inverse-CDF convention, the median is the smallest value at which cumulative probability reaches or exceeds one half.\par}
\[
\med_w(V)=\inf\{a:\textstyle\sum_iw_i\mathbf1\{V_i\le a\}\ge1/2\}.
\]
With $M_t=\med_w(V_{\cdot,t})$, we define the anchored values $Z_{i,t}$ and the law $\Klaw_H^x$ over complete trajectories as
\begin{equation}
Z_{i,t}=V_{i,t} + (m_t - M_t),\qquad
\Klaw_H^x=\sum_{i=1}^{K}w_i(x)\delta_{Z_i(x)}.
\label{eq:law}
\end{equation}
{\color{black}Each atom $\delta_{Z_i}$ represents the entire path $Z_i=(Z_{i,1},\ldots,Z_{i,H})$. A common shift at a lead preserves its scenario ordering and interval widths, but nonmedian deciles need not match the carrier's. The implementation passes gradients through the selected median value and treats its discrete index as fixed (Appendix~\ref{app:theory}).\par}

{\color{black}To find the probability of an event involving several leads, we sum the masses of the paths on which it occurs. For example, the probability of exceeding a threshold $c$ at least once is $\sum_iw_i\mathbf{1}\{\max_t Z_{i,t}>c\}$. This sum is exact for the issued law. Lead-wise exceedance probabilities alone do not determine it, since they do not identify which exceedances share a path.\par}

{\color{black}Algorithm~\ref{alg:kqs-forward} gives the inference procedure. It uses the observed history and frozen carrier quantiles and generates all paths without feeding predicted values back into the forecaster.\par}

\begin{algorithm}[H]
\color{black}
\caption{\textcolor{black}{KQS inference from history and frozen quantiles}}
\label{alg:kqs-forward}
\begin{algorithmic}[1]
\State Repair the nine quantiles and build $A_t$ at each lead.
\State Pool history and the raw $0.1,0.5,0.9$ quantile paths. Use the head to form $r_i$, $w_i$ and $\tau_t$.
\State Compute each scenario's smooth rank $u_i(t)$ at every lead using Eq.~\eqref{eq:kernel}.
\State Map ranks into forecast values $V_{i,t}=A_t(u_i(t))$.
\State Shift all values by $m_t-\med_w(V_{\cdot,t})$ at each lead.
\State \Return the 64 complete paths $Z_i$ with masses $w_i$.
\end{algorithmic}
\end{algorithm}

\section{Structural Properties}
\label{sec:properties}

{\color{black}We first establish the exact centre and median identities. We then bound how the finite marginal approximates the carrier and how perturbing the paths affects Energy. Throughout, we fix the input $x$ and omit it from the notation. Appendix~\ref{app:theory} gives the proofs.\par}

\subsection{Exact Centre and Anchoring}

\begin{proposition}[Rank centre and median anchoring]
\label{prop:centre}
For $w_i\ge0$, $\sum_iw_i=1$ and $\tau_t>0$, the following identities hold even when latent values are tied:
\begin{equation}
\sum_iw_i u_i(t)=\frac12,\qquad \med_w(Z_{\cdot,t})=m_t.
\label{eq:rank-centre}
\end{equation}
\end{proposition}

{\color{black}Exchanging the scenario indices pairs each sigmoid with its reverse, so $\sigma(v)+\sigma(-v)=1$ fixes the weighted coordinate mean. The lower inverse-CDF median shifts by exactly the amount added to every scenario value. That translation fixes the numerical median at $m_t$.\par}

These identities constrain the centre and median without prescribing all marginal quantiles. If all latent scenarios coincide at a lead, for example, every coordinate equals $1/2$ and the anchored marginal collapses to $m_t$. This limiting case demonstrates why the exact median identity must be accompanied by empirical evaluation of marginal dispersion and calibration.

\subsection{Finite-Support Approximation}

{\color{black}At one lead, applying the carrier map to a uniform percentile gives the scalar law $P_A=A_{\#}\operatorname{Unif}[0,1]$, where $\#$ denotes pushforward. The unanchored scenario marginal is $P_V=\sum_iw_i\delta_{A(u_i)}$. Their Wasserstein-1 distance $W_1(P_V,P_A)$ is the minimum expected absolute difference between paired scalar values with these two marginal laws.\par}

\begin{proposition}[Approximation before anchoring]
\label{prop:approximation}
Suppose $r_1<\cdots<r_K$, $w_i>0$, $\sum_iw_i=1$, and $A$ is $L$-Lipschitz on $[0,1]$. With weighted midpoint ranks $v_i=\sum_{j<i}w_j+w_i/2$, the approximation error satisfies
\begin{equation}
W_1(P_V,P_A)\le
\underbrace{L\sum_iw_i|u_i-v_i|}_{\text{coordinate smoothing}}
+\underbrace{\frac{L}{4}\sum_iw_i^2}_{\text{finite support}}.
\label{eq:approximation}
\end{equation}
For uniform weights, the finite-support term is $L/(4K)$.
\end{proposition}

{\color{black}The proof pairs each coordinate in interval $i$ of length $w_i$ with its midpoint $v_i$. Integrating the distance within that interval gives $w_i^2/4$. Moving the midpoint to $u_i$ adds the smoothing cost. In forecast units, the Lipschitz map bounds the resulting distance by $L$ times the coordinate distance.\par}

{\color{black}For distinct latent values, the coordinates approach their weighted midranks as $\tau_t$ decreases. The largest slope of the repaired map, including the linear tails, is $L_t=10\max_j(a_{j+1,t}-a_{j,t})$. Anchoring can add at most the magnitude of the median shift, so $W_1(P_Z,P_A)\le W_1(P_V,P_A)+|m_t-M_t|$ for the anchored marginal $P_Z$. Appendix~\ref{app:approx-proof} gives the translation argument and the smoothing bound.\par}

\subsection{Stability of the Joint Score}

Let $Q$ denote a probability law over complete trajectories $z\in\R^H$, and let $y\in\R^H$ be the realised future. For KQS, $Q=\Klaw_H^x$. To evaluate the joint law over complete trajectories, we use the horizon-normalised distance $d_H(z,y)=H^{-1/2}\|z-y\|_2$ and define the Energy Score \citep{gneiting_strictly_2007} as
\begin{align}
S_E(Q,y)&=\int d_H(z,y)\,dQ(z)\nonumber\\
&\quad-\frac12\iint d_H(z,z')\,dQ(z)\,dQ(z').
\label{eq:energy}
\end{align}
For a finite law, we obtain
\begin{equation}
S_E(Q,y)=\sum_iw_i d_H(z_i,y)
-\frac12\sum_{i,j}w_iw_jd_H(z_i,z_j).
\label{eq:energy-finite}
\end{equation}
The first term measures the expected distance to the observation, while the second subtracts half the expected distance between two independent draws of complete trajectories.

\begin{proposition}[Energy stability]
\label{prop:stability}
Let $Q=\sum_iw_i\delta_{z_i}$ and $\widetilde Q=\sum_iw_i\delta_{\widetilde z_i}$ share nonnegative normalised weights. For every $y\in\R^H$,
\begin{equation}
|S_E(Q,y)-S_E(\widetilde Q,y)|
\le2\sum_iw_i d_H(z_i,\widetilde z_i).
\label{eq:stability}
\end{equation}
\end{proposition}

{\color{black}The reverse triangle inequality bounds the change in the observation term by the weighted scenario displacement. The triangle inequality gives the same bound for the half-weighted pair term. Adding these bounds gives the factor of two and ensures continuity under path perturbations with fixed masses. Separately fitted laws can have different masses, so we compare their scores empirically.\par}

\section{Learning and Evaluation}
\label{sec:evaluation}

{\color{black}The conditioner receives 64 interpolated history values and 32 values from each of the carrier's $0.1$, $0.5$ and $0.9$ quantile paths. From these features it predicts $64\times8$ path coefficients, 64 mass logits and four bandwidth coefficients. All nine quantile trajectories enter the numerical map, including the six that the conditioner does not receive directly.\par}

\subsection{Training the Finite Law}

{\color{black}The population objective for the joint law is expected Energy, $\E_{(X,Y)}[S_E(\Klaw_H^X,Y)]$. The minibatch loss adds two terms to protect marginal quality. The first is the scalar continuous ranked probability score (CRPS) averaged across leads. For a finite law $Q=\sum_iw_i\delta_{z_i}$, this score is}
\begin{align}
S_C(Q,y)&=\frac1H\sum_{t=1}^{H}\biggl[\sum_iw_i|z_{i,t}-y_t|\nonumber\\
&\qquad-\frac12\sum_{i,j}w_iw_j|z_{i,t}-z_{j,t}|\biggr].
\label{eq:training-crps}
\end{align}
Let $p_j=j/10$, $j=1,\ldots,9$, and let $\widehat q_{p_j,t}(Q)$ be the $p_j$-quantile of $Q$'s marginal at lead $t$, using the lower inverse-CDF convention. We define pinball loss $\rho_p(e)$ for prediction error $e$ and average it over these levels and all leads:
\begin{align}
\rho_p(e)&=\max\{pe,(p-1)e\},\nonumber\\
\mathrm{PB}(Q,y)&=\frac{1}{9H}\sum_{t=1}^{H}\sum_{j=1}^{9}
\rho_{p_j}\!\left(y_t-\widehat q_{p_j,t}(Q)\right).
\label{eq:training-pinball}
\end{align}
{\color{black}The second marginal term penalises excess pinball loss relative to the carrier. Its reference score $\mathrm{PB}(q,y)$ uses the carrier's reported quantiles $q_{j/10,t}$ in the same average. To put the scores on a comparable scale, we normalise by}
\[
s(x)=\max\!\left\{H^{-1}\sum_t|q_{0.9,t}-q_{0.1,t}|,\,0.1\right\}.
\]
{\color{black}The floor keeps the denominator away from zero when the carrier interval is narrow. Applying this normaliser to the scores and the carrier-relative penalty gives the training loss}
\begin{align}
\mathcal L_B
&=\E_B\!\left[\frac{S_E(\Klaw_H^X,Y)+0.5S_C(\Klaw_H^X,Y)}{s(X)}\right]\nonumber\\
&\quad+4\left[\E_B\!\left\{\frac{\mathrm{PB}(\Klaw_H^X,Y)-\mathrm{PB}(q,Y)}{s(X)}\right\}\right]_+.
\label{eq:loss}
\end{align}
Here $\E_B$ is the empirical average over a training minibatch and $[a]_+=\max(a,0)$. Applying the positive part after averaging the carrier-relative pinball gap penalises degradation of marginal quantile quality without requiring the marginal laws to be equal.

The forecasting head has 616,788 active parameters and is trained for 1,000 AdamW updates with a learning rate of $3\times10^{-4}$, weight decay of $0.01$, batches of eight sampled with replacement and gradient clipping at one. We retain the original three seeds, 11, 22 and 33, and keep all carrier parameters fixed.

\newcommand{\kqsIntegerWidth}{1.30em}
\newcommand{\kqsAlignedNum}[1]{\kqsSplitDecimal#1\relax}
\def\kqsSplitDecimal#1.#2\relax{%
  \makebox[\kqsIntegerWidth][r]{$#1$}\makebox[1.80em][l]{$\mathord{.}#2$}%
}
\newcommand{\kqsSkillInterval}[3]{%
  \kqsAlignedNum{#1}\hspace{0.25em}[\kqsAlignedNum{#2},\kqsAlignedNum{#3}]%
}

\begin{table*}[!t]
\centering\small
\caption{Matched representation controls. Entries are bounded-symmetric Energy skill points of KQS relative to each control, with paired 95\% dataset-bootstrap intervals. Positive values favour KQS. The final row reports skill-point change per horizon doubling.}
\label{tab:representation-main}
\vspace{2mm}
\begin{tabular}{rccc}
\toprule
$H$ & Same-map Gaussian & Full-quantile numerical & Affine numerical\\
\midrule
96  & \kqsSkillInterval{+0.209}{-0.079}{+0.587} & \kqsSkillInterval{-0.322}{-0.651}{-0.006} & \kqsSkillInterval{+0.026}{-0.295}{+0.373}\\
192 & \kqsSkillInterval{+0.353}{+0.033}{+0.775} & \kqsSkillInterval{-0.216}{-0.635}{+0.246} & \kqsSkillInterval{+0.424}{+0.046}{+0.880}\\
336 & \kqsSkillInterval{+0.565}{+0.278}{+0.887} & \kqsSkillInterval{+0.099}{-0.451}{+0.874} & \kqsSkillInterval{+0.819}{+0.221}{+1.568}\\
720 & \kqsSkillInterval{+0.869}{+0.344}{+1.406} & \kqsSkillInterval{+0.338}{-0.354}{+1.012} & \kqsSkillInterval{+1.203}{+0.317}{+2.081}\\
\midrule
Trend & \kqsSkillInterval{+0.230}{+0.097}{+0.368} & \kqsSkillInterval{+0.239}{+0.063}{+0.417} & \kqsSkillInterval{+0.411}{+0.178}{+0.639}\\
\bottomrule
\end{tabular}
\end{table*}

\subsection{Comparisons and Evaluation Panels}

The representation study uses 740 cases, each with a context of 512 observations, from ETTh1, ETTh2, ETTm1, ETTm2, Electricity, Traffic, Weather and Exchange \citep{zhou_informer_2021,wu_autoformer_2021}. We train separate models at $H\in\{96,192,336,720\}$, with horizons measured in native observations. The same value of $H$ therefore corresponds to different physical durations across datasets.

{\color{black}Our primary representation control retains the carrier repair, interpolation and median anchoring. It replaces the ensemble-relative coordinate with the Gaussian transformation}
\[
u^{\rm G}_{i,t}=\Phi(g_t\widetilde r_{i,t}),
\]
where $\widetilde r$ is the standardised latent ensemble, $g_t=b_t/0.08$ is defined in Eq.~\eqref{eq:bandwidth}, and $\Phi$ is the standard normal CDF. This same-map Gaussian control shares KQS's temporal dictionary, active capacity, initial tensors, training batches and optimiser settings, as well as its scenario-weight parameterisation and initialisation. The fitted weights can nevertheless differ after training, so the comparison matches the construction without requiring identical fitted laws. The full specification is given in Appendix~\ref{app:same-map}.

{\color{black}The two other numerical controls differ in the carrier information used by their decoders. The affine decoder uses the carrier centre and spread, whereas the full-quantile numerical decoder uses all nine values at normal-score knots. The latter leaves 1,988 gain parameters inactive. Activating its gain head gives an exactly capacity-matched sensitivity (Appendix~\ref{app:matched}).\par}

{\color{black}The numerical-system panel uses 1,480 cases for the persistent-rank test and two discrete cosine transform (DCT) decoders, Global-DCT with full-horizon bases and Suffix-DCT with suffix-supported bases. We evaluate external systems on a separate 1,480-case panel from the same datasets. For the KQS and Gaussian ordering comparison, we assign identical carrier values and equal masses on the 740 matched cases and the external cases. All comparisons pair methods on the same targets (Appendix~\ref{app:review-evidence}).\par}

Finally, we assess forecast quality at individual leads on a separate 192-case, twelve-domain H128 panel, checking how closely KQS preserves the carrier's marginal predictive quality. We report this panel independently of the H96--H720 representation study, with its domains, context lengths and metric conventions specified in Appendix~\ref{app:experimental-protocol}.

\subsection{Scores and Uncertainty}

{\color{black}Energy scores the distribution over complete paths. Variogram compares forecast and realised increments at specified lags and is sensitive to temporal dependence. Lead-wise evaluation uses pinball loss, the mean absolute error (MAE) of the predictive median, calibration, marginal continuous ranked probability score (CRPS) and the 80\% interval score. To compare methods across datasets, we use bounded-symmetric skill for nonnegative mean losses $S_{d,A}$ and $S_{d,B}$ on dataset $d$.\par}
\begin{equation}
\operatorname{Skill}(A,B)=\frac1D\sum_{d=1}^{D}
\frac{200(S_{d,B}-S_{d,A})}{|S_{d,B}|+|S_{d,A}|+10^{-12}}.
\label{eq:skill}
\end{equation}
{\color{black}Positive skill points favour $A$, and the denominator remains defined when both losses are zero. Because the denominator uses both losses, skill points are distinct from percentage reductions. We average seeds within each dataset before computing its effect, then estimate paired 95\% intervals from 10,000 dataset-bootstrap draws. For the trend against $\log_2H$, each draw keeps the four horizons for a dataset together. The resulting slope measures skill-point change per horizon doubling.\par}

\section{Empirical Results}

{\color{black}The results distinguish three sources of evidence (Table~\ref{tab:headline-results}). Matched fits compare forecast laws, and value swaps test the fitted numerical values with the ordering fixed. The identical-marginal comparisons instead isolate temporal ordering. Finally, the external benchmarks compare complete systems under their respective fitting protocols.\par}

\begin{table*}[!t]
\centering\small\color{black}
\caption{\textcolor{black}{Three comparisons at H720. Panels A and B hold ordering and the marginals fixed, respectively. Panel C compares complete systems. Persistent ranks and DCT use the numerical-system panel. The 1,480-case Gaussian ordering test and the external systems use the separate external panel. KQS uses 64 paths. Entries are bounded-symmetric skill points with paired 95\% dataset-bootstrap intervals. Positive values favour KQS.}}
\label{tab:headline-results}
\vspace{2mm}
\setlength{\tabcolsep}{3pt}
\renewcommand{\kqsIntegerWidth}{2.30em}
\begin{tabular}{@{}lrcc@{}}
\toprule
Comparison & Cases & Energy & Variogram\\
\midrule
\multicolumn{4}{@{}l}{\textbf{A. Fitted values with ordering held fixed}}\\
Switch to KQS values under KQS ordering & 740 & \kqsSkillInterval{+0.932}{+0.340}{+1.531} & \textemdash\\
Switch to KQS values under Gaussian ordering & 740 & \kqsSkillInterval{+0.929}{+0.348}{+1.526} & \textemdash\\
\midrule
\multicolumn{4}{@{}l}{\textbf{B. Temporal ordering with identical marginals}}\\
Persistent ranks, fitted KQS values & 1,480 & \kqsSkillInterval{+3.580}{+1.823}{+5.218} & \kqsSkillInterval{+5.469}{+2.143}{+9.664}\\
Persistent ranks, raw carrier values & 1,480 & \kqsSkillInterval{+3.617}{+1.845}{+5.271} & \kqsSkillInterval{+7.580}{+2.606}{+14.628}\\
Gaussian ordering, raw carrier values & 740 & \kqsSkillInterval{-0.007}{-0.112}{+0.088} & \kqsSkillInterval{+0.168}{+0.051}{+0.299}\\
Gaussian ordering, raw carrier values & 1,480 & \kqsSkillInterval{+0.050}{-0.012}{+0.113} & \kqsSkillInterval{+0.110}{+0.020}{+0.217}\\
Gaussian ordering, fitted KQS values & 740 & \kqsSkillInterval{-0.008}{-0.112}{+0.086} & \kqsSkillInterval{+0.087}{-0.013}{+0.201}\\
Gaussian ordering, fitted Gaussian values & 740 & \kqsSkillInterval{-0.011}{-0.104}{+0.075} & \kqsSkillInterval{+0.264}{+0.107}{+0.441}\\
\midrule
\multicolumn{4}{@{}l}{\textbf{C. Separately fitted systems}}\\
TimePrism with 64 paths & 1,480 & \kqsSkillInterval{+41.85}{+23.26}{+62.53} & \kqsSkillInterval{+78.03}{+30.50}{+126.34}\\
TimePrism with 625 paths & 1,480 & \kqsSkillInterval{+30.55}{+17.89}{+43.01} & \textemdash\\
Suffix-DCT & 1,480 & \kqsSkillInterval{+1.74}{+0.84}{+2.57} & \textemdash\\
Global-DCT & 1,480 & \kqsSkillInterval{+11.51}{+6.22}{+15.85} & \textemdash\\
TimeMCL carrier adapter & 1,480 & \kqsSkillInterval{+3.95}{+2.15}{+5.45} & \textemdash\\
TACTiS-2 carrier adapter & 1,480 & \kqsSkillInterval{+4.20}{+2.18}{+5.96} & \textemdash\\
\bottomrule
\end{tabular}
\end{table*}

\subsection{\textcolor{black}{Fitted Laws and Numerical Values}}
\label{sec:representation-results}

{\color{black}On the 740 matched cases, KQS's fitted-law Energy advantage over the same-map Gaussian decoder increased from $+0.209$ points at H96 to $+0.869\,[+0.344,+1.406]$ at H720. This is a $0.862\%$ mean within-dataset loss reduction at H720, with positive effects in seven of eight datasets. The fitted trend was $+0.230\,[+0.097,+0.368]$ points per horizon doubling (Table~\ref{tab:representation-main}). Both fits used the same numerical map, but their forecast values and masses could differ. This contrast therefore measures a whole-law improvement, not an ordering-only effect.\par}

{\color{black}At H720, the gain over the affine numerical decoder was $+1.203$ points ($[+0.317,+2.081]$). Against the full-quantile numerical decoder, which uses all nine carrier quantiles, the H720 difference was unresolved at $+0.338$ points ($[-0.354,+1.012]$). Against this control, the positive four-horizon slope persisted when each dataset was omitted in turn (Table~\ref{tab:representation-main} and Appendix~\ref{app:slope-robustness}). The trend compares separate fits at each horizon, rather than different prefixes of one issued forecast.\par}

{\color{black}The sensitivity analyses gave smaller same-map Gaussian effects. Excluding 400 imputed fitting windows gave $+0.438\,[+0.028,+0.863]$ at H720. On 1,480 other archived cases from the same datasets, the original heads gave $+0.387\,[-0.082,+0.907]$ (Appendix~\ref{app:review-evidence}).\par}

{\color{black}The fitted laws also differed in marginal accuracy. KQS lowered pinball loss against the same-map Gaussian and full-quantile numerical decoders at all four horizons on both panels. On the primary H720 panel, the pinball effects were $+1.195\,[+0.564,+1.821]$ and $+0.856\,[+0.379,+1.374]$, respectively. We next tested whether the fitted values also contributed to the Energy gain.\par}

{\color{black}\noindent\textbf{Swapping the fitted values.} We crossed the two fitted marginal grids with both temporal orderings at equal mass. Replacing Gaussian values by KQS values improved H720 Energy by $+0.932\,[+0.340,+1.531]$ points under KQS ordering and $+0.929\,[+0.348,+1.526]$ under Gaussian ordering. Changing only the ordering gave unresolved Energy differences on either fitted grid. Thus, on this equal-mass test, the Energy improvement followed the fitted values. These contrasts are not additive contributions to the original weighted-law difference (Table~\ref{tab:headline-results} and Appendix~\ref{app:review-evidence}).\par}

\subsection{\textcolor{black}{Temporal Ordering with Fixed Marginals}}
\label{sec:fixed-marginal-results}

{\color{black}To isolate ordering, we keep the same sorted values $v_{1,t},\ldots,v_{64,t}$ at each lead $t$. If $\pi_t(i)$ is the rank of path $i$ at that lead, the path receives $v_{\pi_t(i),t}$. Stable sorting uses each rank once, even when values tie. Since every path has mass $1/64$, changing the ranks assigned to each path changes how values are linked through time but leaves the distribution at every lead identical.\par}

{\color{black}For the learned KQS and Gaussian orderings, we use the stable ranks of their saved paths. In the common-rank comparison, the learned template first selects whole KQS paths at cumulative-mass midpoints, whereas the persistent reference keeps each path at the same rank throughout the horizon. On the fitted KQS grid, replacing persistent ranks with the learned arrangement improved H720 Energy by $+3.580\,[+1.823,+5.218]$ and Variogram by $+5.469\,[+2.143,+9.664]$ points. Both gains also appeared with values taken directly from TimesFM (Table~\ref{tab:headline-results} and Appendix~\ref{app:coupling}).\par}

{\color{black}The learned same-map Gaussian decoder provides a separate ordering reference. On the shared raw carrier grid, KQS improved H720 Variogram on all eight datasets in the 740-case panel, with an aggregate effect of $+0.168\,[+0.051,+0.299]$. The Energy difference was unresolved at $-0.007\,[-0.112,+0.088]$. The Variogram gain also appeared on the other 1,480 archived cases from the same datasets. These comparisons establish an advantage in predicting temporal increments against learned Gaussian ordering and a whole-path Energy advantage against persistent ranks, with marginal quality fixed by design.\par}

{\color{black}The scores emphasise different aspects of the forecast. Energy uses distances between complete vectors, whereas Variogram tests expected changes across specified lags. To check the breadth of the Variogram result, we grouped the four ETT datasets as one family. H720 Variogram still improved by $+0.139\,[+0.018,+0.279]$ on the 740 cases. The family-grouped interval on the other panel included zero (Appendix~\ref{app:review-evidence}).\par}

\subsection{\textcolor{black}{System-Level Comparisons}}
\label{sec:system-results}

{\color{black}On the aligned 1,480-case external panel, KQS achieved lower H720 Energy than the evaluated TimePrism system on all eight datasets. The gain was $+41.85$ points ($[+23.26,+62.53]$) at 64 paths each and $+30.55$ points ($[+17.89,+43.01]$) with 64 KQS paths against 625 TimePrism paths. We refitted the official TimePrism core for the raw-series H720 task. The forecasts shared evaluation targets but used different inputs and fitting recipes, so these gains describe the systems as evaluated (Table~\ref{tab:headline-results}).\par}

{\color{black}The absolute losses show the same pattern dataset by dataset (Table~\ref{tab:absolute-timeprism-main}). Nine histories from Electricity and Weather reached the normalisation floor and contributed large losses. We retained them in the primary analysis. Excluding those histories as a sensitivity check left both TimePrism comparisons favourable to KQS on all eight datasets (Appendix~\ref{app:review-evidence}).\par}

\begin{table}[!t]
\centering\small\color{black}
\caption{\textcolor{black}{Absolute history-normalised Energy at H720 on the 1,480 external cases. Entries average cases and fitted seeds within each dataset. Lower is better. Electricity is shown in thousands and Weather in millions.}}
\label{tab:absolute-timeprism-main}
\vspace{2mm}
\begin{tabular}{@{}lrrr@{}}
\toprule
Dataset & \shortstack[r]{KQS\\64 paths} & \shortstack[r]{TimePrism\\64 paths} & \shortstack[r]{TimePrism\\625 paths}\\
\midrule
ETTh1 & 0.7030 & 0.8017 & 0.7664 \\
ETTh2 & 1.0864 & 1.7251 & 1.8167 \\
ETTm1 & 0.6998 & 0.8177 & 0.8369 \\
ETTm2 & 0.9586 & 1.5569 & 1.6091 \\
Electricity & 57.4517 & 131.0489 & 97.4481 \\
Traffic & 0.3906 & 0.5320 & 0.5048 \\
Weather & 1.1830 & 1.3233 & 1.2292 \\
Exchange & 2.1020 & 5.7727 & 3.0233 \\
\bottomrule
\end{tabular}
\end{table}

{\color{black}The published Electricity H24 and Exchange H30 benchmarks measure marginal weighted CRPS rather than joint Energy. TimePrism had lower scores on those windows. We report its published results separately from our refits and give absolute losses by dataset at all four matched horizons (Tables~\ref{tab:absolute-representation-energy}--\ref{tab:absolute-published-crps}).\par}

\subsection{Marginal Forecast Quality}

{\color{black}On the H128 panel, KQS records lower losses than five of the six foundation models on all four marginal metrics (Table~\ref{tab:marginal-main}). The exception is its own carrier, TimesFM-2.5. Turning its quantiles into 64 complete paths changes pinball loss from $0.2528$ to $0.2529$ and preserves its median exactly, giving both forecasts a median MAE of $0.5919$.\par}

\begin{table}[t]
\centering\small\color{black}
\caption{\textcolor{black}{H128 marginal scores on the same 192 cases, weighted equally across twelve domains. Calibration averages single-seed errors. Lower is better.}}
\label{tab:marginal-main}
\vspace{2mm}
\setlength{\tabcolsep}{3pt}
\begin{tabular}{@{}lrrrr@{}}
\toprule
Method & Pinball & \shortstack[r]{Median\\MAE} & \shortstack[r]{Calib.\\$L_1$} & \shortstack[r]{80\% cov.\\error}\\
\midrule
KQS & 0.2529 & \textbf{0.5919} & 0.0394 & 0.0287\\
\href{https://huggingface.co/google/timesfm-2.5-200m-pytorch}{TimesFM-2.5} & \textbf{0.2528} & \textbf{0.5919} & \textbf{0.0390} & \textbf{0.0278}\\
\midrule
\href{https://huggingface.co/NX-AI/TiRex-2}{TiRex-2} & 0.3215 & 0.7431 & 0.0647 & 0.0818\\
\href{https://huggingface.co/amazon/chronos-2}{Chronos-2} & 0.3394 & 0.7997 & 0.0692 & 0.0776\\
\href{https://huggingface.co/Salesforce/moirai-2.0-R-small}{Moirai-2-small} & 0.3420 & 0.7814 & 0.0770 & 0.1007\\
\href{https://huggingface.co/Datadog/Toto-2.0-22m}{Toto2-22M} & 0.3566 & 0.8250 & 0.0767 & 0.0851\\
\href{https://huggingface.co/ibm-research/flowstate}{FlowState r1.1} & 0.3687 & 0.8457 & 0.0937 & 0.1924\\
\bottomrule
\end{tabular}
\end{table}

{\color{black}On the matched-horizon panel, KQS incurred a small H720 pinball cost relative to TimesFM-2.5, at $-0.027\,[-0.054,-0.002]$ skill points. Relative to the same-map Gaussian control, KQS improved the reported marginal scores (Appendix~\ref{app:same-map}).\par}

\subsection{\textcolor{black}{Bandwidth and Scenario Probabilities}}
\label{sec:component-diagnostics}

{\color{black}The fitted bandwidth keeps the percentile coordinates close to weighted midpoint ranks. At H720, the median smoothing factor ranged from 0.0208 to 0.0214 across seeds. Typical rank displacement was 0.44--0.46 percentile points, and the median 80\% interval retained 99.7--99.8\% of the carrier width. Setting the smoothing factor to 0.32 with the latents and masses fixed increased the displacement to 2.46--2.47 points and reduced the retained width to 85.6--85.9\%. The resulting Energy skill relative to the fitted setting was $-0.786\,[-1.300,-0.274]$ points. Stronger smoothing drew the extreme percentile coordinates inward in this test.\par}

{\color{black}In paired refits, the original adaptive range improved H720 Variogram over fixed bandwidth 0.08 by $+0.296\,[+0.090,+0.534]$ points and over the narrower range by $+0.182\,[+0.050,+0.353]$. Both Energy differences were unresolved. These refits support adaptive smoothing for temporal increments without establishing a whole-path Energy advantage over each simpler bandwidth choice.\par}

{\color{black}Learning the masses lets the model assign more probability to some paths than to others, conditional on the history. The H720 Energy effect over the uniform-mass refit was $+0.022\,[-0.169,+0.210]$ points, so the accuracy benefit of that flexibility remains unresolved. The fixed-marginal ordering gains used equal masses at scoring time. The mass ablation and the ordering test therefore answer different questions. Appendix~\ref{app:review-evidence} gives the full diagnostics, including the effect of shifting the path values to anchor the median.\par}

\section{Discussion and Conclusion}
\label{sec:discussion-and-conclusion}

\subsection{\textcolor{black}{Fitted Values and Dependence}}

{\color{black}The frozen carrier maps percentiles to values at each lead, while the head learns which percentiles travel together. Even a smooth percentile path can reflect changes in the carrier's level and spread. The two fitted heads can use the same map but place probability on different percentiles, so sharing the map does not fix the marginals. The Energy advantage over the same-map Gaussian decoder grew with horizon but remained modest at H720. In the separate equal-mass swap, using the fitted KQS values improved Energy under either fixed ordering.\par}

{\color{black}Holding values and masses fixed isolates the role of ordering. Persistent ranks keep an upper-tail path in the upper tail throughout the horizon, whereas KQS can learn when paths change rank. The learned ordering improved Energy and Variogram over persistent ranks on both the fitted and raw carrier grids. Against learned Gaussian ordering on the raw grid, KQS improved Variogram, which scores lagged increments, while Energy remained unresolved. The larger TimePrism gains compare complete systems and do not isolate either fitted values or ordering.\par}

{\color{black}With identical marginals, the expected number of threshold exceedances is fixed, but changing the ordering can alter the chance of a long run above the threshold. Better lagged-increment scores are therefore useful evidence about dependence, even though they do not establish calibration for any given path event.\par}

\subsection{\textcolor{black}{Properties of the Forecast Law}}

{\color{black}These empirical effects are distinct from the structural guarantees in Section~\ref{sec:properties}. The weighted percentiles have an exact centre, and anchoring preserves the carrier median. Other carrier quantiles need not match. Before anchoring, the marginal bound separates smoothing error from finite discretisation. The anchor preserves gaps between scenarios at each lead, but its shift can vary across leads and alter increments. The Energy bound limits score changes under path perturbations with fixed masses.\par}

\subsection{\textcolor{black}{Scope and Outlook}}

{\leavevmode\color{black}We evaluated KQS on univariate series with one frozen TimesFM carrier and 64 paths. Additional cases from the same eight datasets test sensitivity to case selection, rather than transfer to new datasets. On a shared grid, the H720 Energy difference against the history-based Gaussian AR(1) ordering was also unresolved (Appendix~\ref{app:review-evidence}).\par}

{\color{black}The finite law can be scored directly without drawing more trajectories, but the rank kernel still compares pairs of paths. At H720 it took 1.60\,ms for 64 paths and 18.64\,ms for 256 paths on the same RTX A5000 workload, excluding the carrier. A larger support could resolve rarer path events more finely at the cost of more pairwise comparisons, whose number grows quadratically. These timings quantify the cost rather than identify an optimal budget.\par}

{\color{black}A next step would repeat the matched value and ordering comparisons with another frozen carrier on held-out datasets. Comparing sustained threshold exceedances with abrupt one-step changes would test whether the observed ordering gains carry over to these different events. An extension to multivariate forecasts would also need to learn how ranks move together across variables.\par}

\subsection{\textcolor{black}{Conclusion}}

{\color{black}Kernel--Quantile Scenarios (KQS) used a frozen forecaster's quantiles as a numerical map for 64 complete paths. The head produced those paths and their probabilities without autoregressive simulation, preserving the carrier median through a lead-wise shift. The resulting law assigned probabilities directly to events spanning multiple leads.\par}

{\color{black}This study established distinct contributions from fitted values and temporal ordering. Switching to the fitted KQS values improved Energy under either fixed ordering. Changing the ordering alone improved Energy and Variogram over persistent ranks. Together, these findings supported percentile coordinates for compact joint forecasting and provided a basis for evaluating long-horizon event probabilities in the future.\par}

{\color{black}\section*{Reproducibility Statement}}
{\color{black}Appendices~\ref{app:construction}--\ref{app:review-evidence} describe the architecture, proofs, fitting and evaluation, reference interfaces and additional comparisons. Tables~\ref{tab:absolute-representation-energy}--\ref{tab:absolute-published-crps} give absolute scores under their respective protocols.\par}

\label{sec:main-end}
\clearpage

\FloatBarrier
\section*{AI Use Statement}
Generative AI tools (GPT-6 Astra and GPT-6.1 Sol) were used for code assistance, evidence extraction, manuscript restructuring and prose review. All AI-generated content was reviewed, verified, and edited by the authors to ensure accuracy and appropriateness.

\begingroup
\let\KQSbibitem\bibitem
\makeatletter
\@for\KQSid:=baron_correlated_2025,dai_scenarios_2026,pinson_scenarios_2009,qin_general_2010,scheuerer_variogram_2015,wen_copula_2019\do{\expandafter\def\csname KQSblue@\KQSid\endcsname{1}}
\def\bibitem[#1]#2{\ifcsname KQSblue@#2\endcsname\color{black}\else\color{black}\fi\KQSbibitem[#1]{#2}}
\makeatother
\bibliography{references}

@inproceedings{baron_correlated_2025,
  author = {Baron, Ethan and Oreshkin, Boris and Ma, Ruijun and Zhang, Hanyu and Torkkola, Kari and Mahoney, Michael W. and Wilson, Andrew Gordon and Konstantinova, Tatiana},
  title = {Efficiently Generating Correlated Sample Paths from Multi-step Time Series Foundation Models},
  booktitle = {BERT2S Workshop at NeurIPS},
  year = {2025},
  url = {https://arxiv.org/abs/2510.02224}
}

@inproceedings{dai_scenarios_2026,
  author = {Dai, Xilin and Xu, Zhijian and Cai, Wanxu and Xu, Qiang},
  title = {From Samples to Scenarios: A New Paradigm for Probabilistic Forecasting},
  booktitle = {International Conference on Learning Representations},
  year = {2026},
  url = {https://arxiv.org/abs/2509.19975}
}

@article{pinson_scenarios_2009,
  author = {Pinson, Pierre and Madsen, Henrik and Nielsen, Henrik Aa. and Papaefthymiou, George and Kl{\"o}ckl, Bernd},
  title = {From Probabilistic Forecasts to Statistical Scenarios of Short-Term Wind Power Production},
  journal = {Wind Energy},
  year = {2009},
  doi = {10.1002/we.284},
  url = {https://doi.org/10.1002/we.284}
}

@article{qin_general_2010,
  author = {Qin, Tao and Liu, Tie-Yan and Li, Hang},
  title = {A General Approximation Framework for Direct Optimization of Information Retrieval Measures},
  journal = {Information Retrieval},
  year = {2010},
  doi = {10.1007/s10791-009-9124-x},
  url = {https://doi.org/10.1007/s10791-009-9124-x}
}

@article{scheuerer_variogram_2015,
  author = {Scheuerer, Michael and Hamill, Thomas M.},
  title = {Variogram-Based Proper Scoring Rules for Probabilistic Forecasts of Multivariate Quantities},
  journal = {Monthly Weather Review},
  year = {2015},
  doi = {10.1175/MWR-D-14-00269.1},
  url = {https://doi.org/10.1175/MWR-D-14-00269.1}
}

@inproceedings{wen_copula_2019,
  author = {Wen, Ruofeng and Torkkola, Kari},
  title = {Deep Generative Quantile-Copula Models for Probabilistic Forecasting},
  booktitle = {ICML Time Series Workshop},
  year = {2019},
  url = {https://arxiv.org/abs/1907.10697}
}

@article{schefzik_ensemble_2013,
  title   = {Uncertainty Quantification in Complex Simulation Models Using Ensemble Copula Coupling},
  author  = {Schefzik, Roman and Thorarinsdottir, Thordis L. and Gneiting, Tilmann},
  journal = {Statistical Science},
  volume  = {28},
  number  = {4},
  pages   = {616--640},
  year    = {2013},
  doi     = {10.1214/13-STS443},
  url     = {https://doi.org/10.1214/13-STS443}
}

@inproceedings{drouin_tactis_2022,
  title     = {{TACTiS}: Transformer-Attentional Copulas for Time Series},
  author    = {Drouin, Alexandre and Marcotte, {\'E}tienne and Chapados, Nicolas},
  booktitle = {Proceedings of the 39th International Conference on Machine Learning},
  series    = {Proceedings of Machine Learning Research},
  volume    = {162},
  pages     = {5447--5493},
  year      = {2022},
  url = {https://proceedings.mlr.press/v162/drouin22a.html}
}

@inproceedings{ashok_tactis_2024,
  title     = {{TACTiS-2}: Better, Faster, Simpler Attentional Copulas for Multivariate Time Series},
  author    = {Ashok, Arjun and Marcotte, {\'E}tienne and Zantedeschi, Valentina and Chapados, Nicolas and Drouin, Alexandre},
  booktitle = {International Conference on Learning Representations},
  year      = {2024},
  url = {https://proceedings.iclr.cc/paper_files/paper/2024/hash/63796148c99205adb0fcac069cc714d4-Abstract-Conference.html},
  volume = {{2024}},
  pages = {{22897--22924}}
}

@inproceedings{kan_multivariate_2022,
  title     = {Multivariate Quantile Function Forecaster},
  author    = {Kan, Kelvin and Aubet, Fran{\c{c}}ois-Xavier and Januschowski, Tim and Park, Youngsuk and Benidis, Konstantinos and Ruthotto, Lars and Gasthaus, Jan},
  booktitle = {Proceedings of the 25th International Conference on Artificial Intelligence and Statistics},
  series    = {Proceedings of Machine Learning Research},
  volume    = {151},
  pages     = {10603--10621},
  year      = {2022},
  url = {https://proceedings.mlr.press/v151/kan22a.html}
}

@inproceedings{cortes_winner_2025,
  title     = {Winner-takes-all for Multivariate Probabilistic Time Series Forecasting},
  author    = {Cortes, Adrien and Rehm, Remi and Letzelter, Victor},
  booktitle = {Proceedings of the 42nd International Conference on Machine Learning},
  series    = {Proceedings of Machine Learning Research},
  volume    = {267},
  pages     = {11288--11312},
  year      = {2025},
  url = {https://proceedings.mlr.press/v267/cortes25b.html}
}

@inproceedings{datadog_sampler_2025,
  title     = {This Time is Different: An Observability Perspective on Time Series Foundation Models},
  author    = {Cohen, Ben and Khwaja, Emaad and Doubli, Youssef and Lemaachi, Salahidine and Lettieri, Chris and Masson, Charles and Miccinilli, Hugo and Ram{\'e}, Elise and Ren, Qiqi and Rostamizadeh, Afshin and Ogier du Terrail, Jean and Toon, Anna-Monica and Wang, Kan and Xie, Stephan and Xu, Zongzhe and Zhukova, Viktoriya and Asker, David and Talwalkar, Ameet and Abou-Amal, Othmane},
  booktitle = {Advances in Neural Information Processing Systems},
  volume    = {38},
  year      = {2025},
  url = {https://proceedings.neurips.cc/paper_files/paper/2025/hash/48ea942b60e6c52b50ca90e4a40d8ac2-Abstract-Conference.html},
  doi = {{10.52202/085713-1698}},
  pages = {{50907--50951}},
  publisher = {{Curran Associates, Inc.}}
}

@inproceedings{blondel_sorting_2020,
  title     = {Fast Differentiable Sorting and Ranking},
  author    = {Blondel, Mathieu and Teboul, Olivier and Berthet, Quentin and Djolonga, Josip},
  booktitle = {Proceedings of the 37th International Conference on Machine Learning},
  series    = {Proceedings of Machine Learning Research},
  volume    = {119},
  pages     = {950--959},
  year      = {2020},
  url = {https://proceedings.mlr.press/v119/blondel20a.html}
}

@inproceedings{cuturi_ranking_2019,
  title     = {Differentiable {Ranking} and Sorting using Optimal Transport},
  author    = {Cuturi, Marco and Teboul, Olivier and Vert, Jean-Philippe},
  booktitle = {Advances in Neural Information Processing Systems},
  year      = {2019},
  url = {https://proceedings.neurips.cc/paper/2019/hash/d8c24ca8f23c562a5600876ca2a550ce-Abstract.html},
  volume = {{32}},
  publisher = {{Curran Associates, Inc.}}
}

@inproceedings{das_decoder_2024,
  author = {Das, Abhimanyu and Kong, Weihao and Sen, Rajat and Zhou, Yichen},
  title = {A Decoder-Only Foundation Model for Time-Series Forecasting},
  booktitle = {Proceedings of the 41st International Conference on Machine Learning},
  series = {Proceedings of Machine Learning Research},
  volume = {235},
  pages = {10148--10167},
  publisher = {PMLR},
  year = {2024},
  url = {https://proceedings.mlr.press/v235/das24c.html}
}

@article{gneiting_strictly_2007,
  author = {Gneiting, Tilmann and Raftery, Adrian E.},
  title = {Strictly Proper Scoring Rules, Prediction, and Estimation},
  journal = {Journal of the American Statistical Association},
  volume = {102},
  number = {477},
  pages = {359--378},
  year = {2007},
  doi = {10.1198/016214506000001437},
  url = {https://doi.org/10.1198/016214506000001437}
}

@inproceedings{zhou_informer_2021,
  author = {Haoyi Zhou and Shanghang Zhang and Jieqi Peng and Shuai Zhang and Jianxin Li and Hui Xiong and Wancai Zhang},
  title = {{Informer}: Beyond Efficient Transformer for Long Sequence Time-Series Forecasting},
  booktitle = {Proceedings of the AAAI Conference on Artificial Intelligence},
  volume = {35},
  number = {12},
  pages = {11106--11115},
  publisher = {Association for the Advancement of Artificial Intelligence (AAAI)},
  year = {2021},
  doi = {10.1609/aaai.v35i12.17325},
  eprint = {2012.07436},
  archiveprefix = {arXiv},
  url = {https://doi.org/10.1609/aaai.v35i12.17325}
}

@inproceedings{wu_autoformer_2021,
  author = {Haixu Wu and Jiehui Xu and Jianmin Wang and Mingsheng Long},
  title = {{Autoformer}: Decomposition Transformers with Auto-Correlation for Long-Term Series Forecasting},
  booktitle = {Advances in Neural Information Processing Systems},
  volume = {34},
  pages = {22419--22430},
  publisher = {Curran Associates, Inc.},
  year = {2021},
  eprint = {2106.13008},
  archiveprefix = {arXiv},
  url = {https://proceedings.neurips.cc/paper/2021/hash/bcc0d400288793e8bdcd7c19a8ac0c2b-Abstract.html}
}

@misc{google_timesfm_2025,
  author = {{Google Research}},
  title = {{TimesFM-2.5-200M}: Model Card},
  year = {2025},
  howpublished = {Hugging Face},
  url = {https://huggingface.co/google/timesfm-2.5-200m-pytorch}
}

@inproceedings{woo_unified_2024,
  author = {Woo, Gerald and Liu, Chenghao and Kumar, Akshat and Xiong, Caiming and Savarese, Silvio and Sahoo, Doyen},
  title = {Unified Training of Universal Time Series Forecasting Transformers},
  booktitle = {Proceedings of the 41st International Conference on Machine Learning},
  series = {Proceedings of Machine Learning Research},
  volume = {235},
  pages = {53140--53164},
  publisher = {PMLR},
  year = {2024},
  url = {https://proceedings.mlr.press/v235/woo24a.html}
}
\endgroup

\clearpage
\section*{Checklist}
\begin{enumerate}

  \item For all models and algorithms presented, check if you include:
  \begin{enumerate}
    \item A clear description of the mathematical setting, assumptions, algorithm, and/or model. [\textbf{Yes}. Sections~\ref{sec:method}--\ref{sec:evaluation} and Appendix~\ref{app:construction}.]
    \item An analysis of the properties and complexity (time, space, sample size) of any algorithm. [\textbf{Yes}. Section~\ref{sec:properties} and Appendix~\ref{app:construction} describe the properties and direct evaluation costs.]
    \item (Optional) Anonymized source code, with specification of all dependencies, including external libraries. [\textcolor{black}{\textbf{No}. The manuscript gives the forward pass and scoring details. A public source release is planned upon acceptance.}]
  \end{enumerate}

  \item For any theoretical claim, check if you include:
  \begin{enumerate}
    \item Statements of the full set of assumptions of all theoretical results. [\textbf{Yes}. Section~\ref{sec:properties}.]
    \item Complete proofs of all theoretical results. [\textbf{Yes}. Appendix~\ref{app:theory}.]
    \item Clear explanations of any assumptions. [\textbf{Yes}. Section~\ref{sec:properties} states the fixed-weight assumptions and distinguishes the two marginal bounds.]
  \end{enumerate}

  \item For all figures and tables that present empirical results, check if you include:
  \begin{enumerate}
    \item The code, data, and instructions needed to reproduce the main experimental results (either in the supplemental material or as a URL). [\textcolor{black}{\textbf{No}. The appendix reports case counts, evaluation rules and absolute scores. A complete executable reproduction package is not part of this response.}]
    \item All the training details (e.g., data splits, hyperparameters, how they were chosen). [\textcolor{black}{\textbf{Yes} for the documented fits. Appendices~\ref{app:construction}--\ref{app:review-evidence} give training, validation and evaluation protocols and the recorded split boundaries.}]
    \item A clear definition of the specific measure or statistics and error bars (e.g., with respect to the random seed after running experiments multiple times). [\textbf{Yes}. Section~\ref{sec:evaluation} and Appendix~\ref{app:experimental-protocol}.]
    \item A description of the computing infrastructure used. (e.g., type of GPUs, internal cluster, or cloud provider). [\textcolor{black}{\textbf{Yes} for the documented runs. Appendix~\ref{app:construction} identifies the GPUs, and Appendix~\ref{app:review-evidence} gives the timing scope.}]
  \end{enumerate}

  \item If you are using existing assets (e.g., code, data, models) or curating/releasing new assets, check if you include:
  \begin{enumerate}
    \item Citations of the creator if your work uses existing assets. [\textcolor{black}{\textbf{Yes} for the cited forecasters, benchmarks and scoring methods in Sections~\ref{sec:related}--\ref{sec:evaluation} and Appendix~\ref{app:external}.}]
    \item The license information of the assets, if applicable. [\textcolor{black}{\textbf{Partly}. Table~\ref{tab:marginal-main} links the checkpoint cards. These report Apache-2.0 except Moirai-2-small (CC BY-NC 4.0). Upstream dataset terms were not independently verified.}]
    \item New assets either in the supplemental material or as a URL, if applicable. [\textcolor{black}{\textbf{No}. No new code release accompanies this response.}]
    \item Information about consent from data providers/curators. [\textbf{Not Applicable}. We use only existing benchmark datasets and do not collect any new participant data.]
    \item Discussion of sensible content if applicable, e.g., personally identifiable information or offensive content. [\textbf{Not Applicable}. The datasets used do not contain personally identifiable information or offensive content.]
  \end{enumerate}

  \item If you used crowdsourcing or conducted research with human subjects, check if you include:
  \begin{enumerate}
    \item The full text of instructions given to participants and screenshots. [\textbf{Not Applicable}. No crowdsourcing or human-subject experiment was conducted.]
    \item Descriptions of potential participant risks, with links to Institutional Review Board (IRB) approvals if applicable. [\textbf{Not Applicable}. No crowdsourcing or human-subject experiment was conducted.]
    \item The estimated hourly wage paid to participants and the total amount spent on participant compensation. [\textbf{Not Applicable}. No crowdsourcing or human-subject experiment was conducted.]
  \end{enumerate}

\end{enumerate}
\clearpage
\appendix
\setcounter{table}{0}
\renewcommand{\thetable}{A.\arabic{table}}
\renewcommand{\theHtable}{appendix.\arabic{table}}
\onecolumn
\aistatstitle{KQS: Kernel Quantile-Coordinate Scenario Laws for Long-Horizon Forecasting\\Appendix}

\section{Construction and optimisation}
\label{app:construction}

\noindent\textbf{Conditioner and temporal dictionary:}~We use linear interpolation to resample the history to 64 coordinates and each of the carrier's 0.1, 0.5 and 0.9 trajectories to 32 coordinates. We concatenate these inputs into a 160-dimensional vector and pass it through two blocks of width 496, each comprising an affine transformation, a sigmoid linear unit (SiLU) and layer normalisation (LayerNorm). We then use a linear head to map the resulting conditioner state to $64\times8$ scenario coefficients and 64 mass logits.

At normalised lead $\xi_t=(t-\tfrac12)/H$, we construct the dictionary from eight global cosine functions and fourteen local sine-squared functions:
\begin{equation}
 \color{black}\widetilde B^{\rm glob}_c(t)=\cos(\pi c\xi_t),\quad c=0,\ldots,7,\qquad
 \color{black}\widetilde B_{a,j}(t)=\sin^2\{\pi\operatorname{clip}(a\xi_t-j,0,1)\},
\end{equation}
{\color{black}Here $a\in\{2,4,8\}$ and $j=0,\ldots,a-1$. Index the 22 raw rows by $b$. Divide each row $\widetilde B_b$ by its discrete root-mean-square value floored at $10^{-6}$ to obtain $B_b$. The eight learned mixtures are $\psi_k(t)=(MB)_{kt}$.\par}

\noindent\textbf{Smoothing scale and quantile map:}~We apply a four-output linear head to the conditioner state to obtain the coefficients $\beta_k(x)$, which control the smoothing factor in Equation~\eqref{eq:bandwidth}. This factor begins at 0.08 and remains between 0.02 and 0.32.

{\color{black}Let $p_j=j/10$ for $j=1,\ldots,9$. The repaired anchors satisfy $a_{5,t}=q_{0.5,t}$, $a_{j,t}=\min(q_{p_j,t},a_{j+1,t})$ for $j=4,\ldots,1$, and $a_{j,t}=\max(q_{p_j,t},a_{j-1,t})$ for $j=6,\ldots,9$. For interpolation we set\par}
\begin{equation}
 v=10u-1,\qquad j=\operatorname{clip}(\lfloor v\rfloor,0,7).
\end{equation}
With anchors indexed as $a_{1,t},\ldots,a_{9,t}$, we interpolate using
\begin{equation}
 A_t(u)=a_{j+1,t}+(v-j)\bigl(a_{j+2,t}-a_{j+1,t}\bigr).
 \label{eq:carrier-interpolation}
\end{equation}
The same expression extends the endpoint slopes outside the nine reported probabilities, while weighted quantiles follow the inverse-CDF convention used for median anchoring.

\noindent\textbf{Computational cost:}~For $K$ scenarios, $H$ leads and $R$ temporal factors, forming the latent paths costs $O(KRH)$ arithmetic operations. Direct evaluation of all weighted logistic coordinates then costs $O(K^2H)$, followed by $O(KH)$ carrier interpolation and $O(HK\log K)$ sorting for inverse-CDF medians. To avoid storing the full $K\times K\times H$ tensor at once, the implementation evaluates logistic pairs in lead blocks.  These operation counts cover the scenario construction and exclude the frozen carrier and conditioner.

\noindent\textbf{Training configuration:}~We train the active forecasting head, which has 616,788 parameters, for 1,000 AdamW updates with a learning rate of $3\times10^{-4}$, weight decay of 0.01, batches of eight cases sampled with replacement and gradient norm clipping at one. We repeat this training configuration for seeds 11, 22 and 33.

{\color{black}The recorded representation and sensitivity refits used NVIDIA RTX A5000 and A6000 GPUs. The measured coordinate-kernel workloads used a single RTX A5000 with float32 arithmetic, batch size eight and 96-lead blocks (Appendix~\ref{app:review-evidence}).\par}

We fit the model on 3,334 cases from 30 domains and use a separate 192-case set from six held-out domains for configuration selection. The adaptive-kernel variant was selected from six candidates, and the reported checkpoint is taken at update 1,000.

\section{Proofs of the Structural Properties}
\label{app:theory}

Throughout the proofs, we condition on one observed input and use nonnegative scenario masses that sum to one. We discard zero-mass atoms without changing the law. For the approximation result, we additionally assume positive masses and distinct ordered latent values, while allowing ties in the centre and anchoring identities. For the Energy bound, we compare laws that share a weight vector and use the same horizon-normalised Euclidean metric.

\subsection{Proof of Proposition~\ref{prop:centre}}

\noindent\textbf{Rank centre:}~We fix a lead and write $r_i=r_i(t)$, $\tau=\tau_t>0$ and $u_i=\sum_jw_j\sigma((r_i-r_j)/\tau)$. We then exchange the finite summation indices to obtain
\begin{align}
\sum_iw_i u_i
&=\frac12\sum_{i,j}w_iw_j\left[
\sigma\!\left(\frac{r_i-r_j}{\tau}\right)
+\sigma\!\left(\frac{r_j-r_i}{\tau}\right)\right]\\
&=\frac12\sum_{i,j}w_iw_j
=\frac12\left(\sum_iw_i\right)^2
=\frac12.
\end{align}
Because the identity $\sigma(a)+\sigma(-a)=1$ also holds for $a=0$, the argument includes diagonal terms and tied pairs without requiring distinct latent values.

\noindent\textbf{Median anchoring:}~We define $F_V(a)=\sum_iw_i\mathbf1\{V_i\le a\}$ and $M=\inf\{a:F_V(a)\ge1/2\}$. Under a common translation $c$, we have $F_{V+c}(a)=F_V(a-c)$, so
\[
\inf\{a:F_{V+c}(a)\ge1/2\}=M+c.
\]
We now take $c=m-M$ to obtain $\med_w(Z)=m$, with finite support and unit total mass ensuring that the lower inverse-CDF median exists. The argument remains valid when values coincide or cumulative weight is exactly one half.

\subsection{Proof of Proposition~\ref{prop:approximation}}
\label{app:approx-proof}

We compare the unanchored scenario marginal $P_V=\sum_iw_i\delta_{A(u_i)}$ with the scalar carrier law $P_A=A_{\#}\operatorname{Unif}[0,1]$. Their Wasserstein-1 distance measures the smallest expected absolute difference between two scalar values with these prescribed distributions:
\[
W_1(P_V,P_A)
=\inf_{\pi\in\Pi(P_V,P_A)}\int_{\R^2}|a-b|\,d\pi(a,b).
\]
Here $\Pi(P_V,P_A)$ is the set of joint probability laws whose first and second marginals are $P_V$ and $P_A$, respectively. Each such law is a coupling: it specifies how values from the two distributions are paired. Any particular coupling therefore gives an upper bound on $W_1$, because its expected distance cannot be smaller than the infimum over all couplings.

We define cumulative masses $c_0=0$, $c_i=\sum_{j\le i}w_j$, intervals $I_i=[c_{i-1},c_i]$ and midpoints $v_i=(c_{i-1}+c_i)/2$. For $U\sim\operatorname{Unif}[0,1]$, we pair the scenario value $A(u_i)$ with the carrier value $A(U)$ whenever $U\in I_i$. Each interval has probability $w_i$ (also its length), so the paired values have laws $P_V$ and $P_A$. Shared endpoints can be assigned to either interval because each endpoint has zero Lebesgue measure. Therefore, this coupling construction gives
\begin{align}
W_1(P_V,P_A)
&\le\sum_i\int_{I_i}|A(u_i)-A(v)|\,dv\\
&\le L\sum_i\int_{I_i}|u_i-v|\,dv\\
&\le L\sum_iw_i|u_i-v_i|
+L\sum_i\int_{I_i}|v_i-v|\,dv.
\end{align}
The second line uses the $L$-Lipschitz property of $A$ to bound numerical differences by coordinate differences. The third inserts the midpoint $v_i$ through $|u_i-v|\le|u_i-v_i|+|v_i-v|$; the first term is constant over $I_i$, so its integral is $w_i|u_i-v_i|$. Since $I_i$ has length $w_i$ and midpoint $v_i$, we obtain
\[
\int_{I_i}|v_i-v|\,dv
=2\int_0^{w_i/2}s\,ds=\frac{w_i^2}{4}.
\]
We substitute this integral into the bound to obtain Equation~\eqref{eq:approximation}. For $w_i=1/K$, we have $\sum_iw_i^2=1/K$, yielding the stated finite-support term. Our explicit coupling need not be optimal for the bound to hold.

For distinct ordered latent values $r_1<\cdots<r_K$, the difference $r_i-r_j$ is positive when $j<i$ and negative when $j>i$. As $\tau\downarrow0$, the sigmoid therefore satisfies
\[
\sigma\!\left(\frac{r_i-r_j}{\tau}\right)
\longrightarrow
\begin{cases}
1, & j<i,\\
\tfrac12, & j=i,\\
0, & j>i.
\end{cases}
\]
The self-term is $\sigma(0)=1/2$ for every $\tau>0$. Since the sum is finite, we can take the limit term by term:
\[
\begin{aligned}
\lim_{\tau\downarrow0}\sum_jw_j\sigma\!\left(\frac{r_i-r_j}{\tau}\right)
&=\sum_jw_j\lim_{\tau\downarrow0}\sigma\!\left(\frac{r_i-r_j}{\tau}\right)\\
&=\sum_{j<i}w_j\cdot1+w_i\cdot\frac12+\sum_{j>i}w_j\cdot0\\
&=\sum_{j<i}w_j+\frac{w_i}{2}=v_i.
\end{aligned}
\]
{\color{black}Tied latent values share the midpoint rank of the tied group. For distinct latent values with minimum gap $\Delta=\min_{i\ne j}|r_i-r_j|>0$, the error of each off-diagonal sigmoid against its hard comparison is at most $\exp(-\Delta/\tau_t)$. The diagonal half contribution is exact. Therefore $|u_i-v_i|\le (1-w_i)\exp(-\Delta/\tau_t)$ and summing with weights gives $(1-\sum_iw_i^2)\exp(-\Delta/\tau_t)$. The exact Lipschitz constant $L_t$ is the largest slope of the repaired interpolation, since the tails reuse the end segments.

For $P_Z$ obtained by translating $P_V$ by $d_t=m_t-M_t$, pairing each atom with its translate gives $W_1(P_Z,P_V)\le |d_t|$. The difference of their means gives the matching lower bound. The triangle inequality now gives $W_1(P_Z,P_A)\le W_1(P_V,P_A)+|d_t|$. This extension is a bound, not exact preservation of the carrier marginal.\par}

\subsection{Proof of Proposition~\ref{prop:stability}}

We define $\Delta_i=d_H(z_i,\widetilde z_i)$ and $D=\sum_iw_i\Delta_i$, then apply the reverse triangle inequality to obtain
\[
\left|\sum_iw_i d_H(z_i,y)-\sum_iw_i d_H(\widetilde z_i,y)\right|
\le\sum_iw_i\Delta_i=D.
\]
For the pairwise term, inserting $\widetilde z_i$ and $\widetilde z_j$ as intermediate points and applying the triangle inequality twice gives
\begin{align*}
d_H(z_i,z_j)
&\le d_H(z_i,\widetilde z_i)+d_H(\widetilde z_i,z_j)\\
&\le d_H(z_i,\widetilde z_i)+d_H(\widetilde z_i,\widetilde z_j)
+d_H(\widetilde z_j,z_j)\\
&=\Delta_i+d_H(\widetilde z_i,\widetilde z_j)+\Delta_j.
\end{align*}
Rearranging, and then repeating the argument with the original and perturbed paths interchanged, gives the two bounds
\begin{align*}
d_H(z_i,z_j)-d_H(\widetilde z_i,\widetilde z_j)&\le\Delta_i+\Delta_j,\\
d_H(\widetilde z_i,\widetilde z_j)-d_H(z_i,z_j)&\le\Delta_i+\Delta_j.
\end{align*}
Together, these inequalities give
\[
|d_H(z_i,z_j)-d_H(\widetilde z_i,\widetilde z_j)|
\le\Delta_i+\Delta_j.
\]

Applying the triangle inequality with a factor $1/2$ (the coefficient of the pairwise term in Equation~\eqref{eq:energy}) inside this weighted sum gives
\begin{align}
\frac12\left|\sum_{i,j}w_iw_j\bigl[d_H(z_i,z_j)-d_H(\widetilde z_i,\widetilde z_j)\bigr]\right|
&\le\frac12\sum_{i,j}w_iw_j(\Delta_i+\Delta_j)\nonumber\\
&=\frac12\left[\left(\sum_iw_i\Delta_i\right)\left(\sum_jw_j\right)
+\left(\sum_iw_i\right)\left(\sum_jw_j\Delta_j\right)\right]\nonumber\\
&=\frac12(D\cdot1+1\cdot D)=D.
\end{align}
Each double sum reduces to $D$ because the masses sum to one. The observation term contributes at most $D$ and the half-weighted pairwise term contributes at most $D$, so the total score difference is bounded by $D+D=2D$. Since our argument relies on the triangle inequalities and the stated common weights, it applies to any such scenario perturbations without requiring a property of the logistic kernel.

\noindent\textbf{Scope of the results:}~ The rank-centre and median identities are exact properties of the construction. The finite-support result bounds approximation of the scalar carrier law with a separate translation term for the anchored law, while the Energy result controls score changes under fixed-mass trajectory perturbations. Predictive performance and calibration are evaluated empirically.

\section{Evaluation protocol and scoring}
\label{app:experimental-protocol}

We use distinct evaluation inventories for representation, system-level and marginal comparisons. We describe the panels and comparison designs together before specifying the score definitions, aggregation rules and uncertainty estimates.

\subsection{Evaluation panels and comparison design}

{\color{black}\noindent\textbf{Numerical-system panel.} This inventory contains 1,480 cases from ETTh1, ETTh2, ETTm1, ETTm2, Electricity, Traffic, Weather and Exchange. Its 64-path Global-DCT and Suffix-DCT controls use eight global cosine coefficients and 28 suffix-localised coordinates with rank-sixteen factorisation, respectively. Both have about $640\,000$ trainable parameters and learned masses. The external models are scored on a separate 1,480-case inventory from the same datasets (Table~\ref{tab:absolute-external-energy}).\par}

TimeMCL and TACTiS-2 provide carrier-conditioned system-level references, with their adapter protocols and frozen forecast sources specified in Appendix~\ref{app:external}.

\noindent\textbf{Matched representation panel:}~The matched panel contains 740 context-512 cases from the same eight datasets, with models trained separately at $H\in\{96,192,336,720\}$ for seeds 11, 22 and 33. Within each comparison, KQS and its matched controls receive the same observed history and all nine carrier quantile trajectories and share the conditioner, temporal dictionary, scenario-mass parameterisation, initial parameter tensors, training batches, optimisation objective, $1{,}000$ updates and median-anchoring procedure.

{\color{black}On the 740-case panel, the H720 targets lie within the following half-open test intervals in zero-based source indices. The 512 context observations precede the origin.

{\centering\small
\begin{tabular}{lr@{\qquad}lr}
ETTh1 & $[11520,14400)$ & ETTh2 & $[11520,14400)$ \\
ETTm1 & $[46080,57600)$ & ETTm2 & $[46080,57600)$ \\
Electricity & $[21044,26304)$ & Traffic & $[14036,17544)$ \\
Weather & $[42157,52696)$ & Exchange & $[6071,7588)$
\end{tabular}\par}
}

{\color{black}The primary full-quantile control leaves the 1,988-parameter gain head inactive, with 614,800 active parameters versus 616,788 for KQS. Its gain-matched sensitivity activates this head. The same-map Gaussian and affine controls use all 616,788 active parameters.\par}

The affine numerical control standardises the shared latent ensemble and maps it into forecast space using carrier centre and spread. The full-quantile numerical control instead maps standardised latent values through a piecewise-linear spline defined by all nine carrier quantiles at normal-score knots, as detailed in Appendix~\ref{app:fullquantile}. The same-map Gaussian control uses the exact KQS carrier interpolation, carrier repair and median anchor, but replaces the ensemble-relative weighted logistic coordinate with a Gaussian transformation of standardised latent values. Appendix~\ref{app:same-map} gives this construction.

\noindent\textbf{Fixed-marginal temporal comparison:}~To isolate temporal organisation, we re-discretise each fitted H720 law at the 64 midpoint probabilities, producing 64 equal-mass numerical values at every lead. We then connect these values using either the learned KQS temporal ordering or persistent common-rank coupling, which retains the same marginal rank throughout the horizon. The two constructions therefore have identical sorted values and masses at every lead, so score differences reflect only their temporal assembly. Appendix~\ref{app:coupling} reports the corresponding identical-marginal checks and carrier-grid repetition.

\noindent\textbf{Marginal evaluation panel:}~The separate H128 panel contains 192 cases, with sixteen cases from each of twelve domains: Australian electricity demand, Bitcoin, CDC FluView ILINet, COVID-19 energy, GFC17 load, NN5 daily, Oikolab weather, pedestrian counts, residential load power, monthly tourism, hourly traffic and wind power. The panel uses context lengths of 128, 256 and 512 for 89, 60 and 43 cases, respectively, with scores respecting the observed-target masks. Its cases are distinct from those in the 740-case matched-horizon study.

{\color{black}For Table~\ref{tab:marginal-main}, we scored KQS against the archived forecasts from all six official checkpoints on the same cases and target masks. We averaged KQS losses over three seeds within each domain. The paired 95\% domain-bootstrap intervals for both pinball and median MAE favour KQS over Chronos-2, Moirai-2-small, Toto2-22M and FlowState r1.1. Against TiRex-2, both point estimates favour KQS but both intervals cross zero. These comparisons assess lead-wise accuracy, not temporal ordering.\par}

\subsection{Scores, aggregation and uncertainty}
We use Energy as the primary complete-path score and Variogram loss as a dependence-sensitive diagnostic, alongside marginal evaluation with pinball loss, predictive-median MAE, calibration, marginal CRPS and interval score where available. Each nonnegative score is compared using Equation~\eqref{eq:skill}, with the dataset-wise terms averaged under equal dataset weights.

We average training seeds within each dataset before estimating uncertainty from 10,000 dataset-bootstrap draws, which give paired 95\% intervals. For the horizon interaction, we regress seed-averaged dataset-level Energy skill on $\log_2 H$, so the fitted coefficient measures skill-point change per horizon doubling. Resampling each dataset's complete vector of four horizon effects preserves the within-dataset dependence across $H\in\{96,192,336,720\}$. Appendix~\ref{app:slope-robustness} supplements this analysis with dataset-wise and leave-one-dataset-out diagnostics.

For marginal quantiles $\widehat q_{p_j,t}$ at $p_j=j/10$, pinball loss averages $\rho_{p_j}(y_t-\widehat q_{p_j,t})$ over the nine levels and observed leads, where $\rho_p(e)=\max\{pe,(p-1)e\}$. Median MAE averages $|y_t-\widehat q_{0.5,t}|$. Marginal CRPS for a finite law is
\[
 S_C(Q,y)=\frac1H\sum_t\left[\sum_iw_i|z_{i,t}-y_t|-\frac12\sum_{i,j}w_iw_j|z_{i,t}-z_{j,t}|\right].
\]
{\color{black}With $l_t=\widehat q_{0.1,t}$ and $v_t=\widehat q_{0.9,t}$, the 80\% interval score averages $v_t-l_t+10[l_t-y_t]_++10[y_t-v_t]_+$. Calibration $L_1$ averages absolute differences between empirical and nominal coverage. We first compute coverage errors separately for each fitted seed and then average them. Table~\ref{tab:review-calibration} in Appendix~\ref{app:review-evidence} reports this H128 result, the pooled-coverage diagnostic and the distinct casewise H720 results.\par}

{\color{black}The Variogram score \citep{scheuerer_variogram_2015} measures agreement in increments. We use exponent $1/2$, inverse-lag weights and the list $\mathcal L_H=(1,\min\{24,H-1\},\min\{72,H-1\})$, including repeated entries at short horizons. The resulting diagnostic is\par}
\[
 S_V(Q,y)=\frac{\displaystyle\sum_{\ell\in\mathcal L_H}\frac{1}{\ell(H-\ell)}\sum_{t=1}^{H-\ell}\left(\sum_iw_i|z_{i,t+\ell}-z_{i,t}|^{1/2}-|y_{t+\ell}-y_t|^{1/2}\right)^2}{\displaystyle\sum_{\ell\in\mathcal L_H}1/\ell}.
\]

\section{Matched representation controls}
\label{app:matched}

We compare KQS with the affine numerical, full-quantile numerical and same-map Gaussian controls. We specify each decoder and its shared modelling components, then collect the corresponding horizon effects, marginal diagnostics and robustness checks.

\subsection{Affine numerical control}
We use $r_{i,t}$ for the latent representation, $w_i$ for its learned scenario mass and $m_t=q_{0.5,t}$ for the carrier median. Although the two models share parameterisations and initialisation, their fitted latent values and masses can differ. For the affine numerical control, we standardise the weighted latent ensemble and map it directly into forecast units:
\begin{equation}
\color{black}
\begin{aligned}
\bar r_t&=\sum_iw_i r_{i,t},\qquad s_t=\left(\sum_iw_i(r_{i,t}-\bar r_t)^2+10^{-6}\right)^{1/2},\\
c_t&=\frac{\max(a_{9,t}-a_{1,t},10^{-4})}{\Phi^{-1}(0.9)-\Phi^{-1}(0.1)},\\
V^{\rm aff}_{i,t}&=m_t+c_t g_t(r_{i,t}-\bar r_t)/s_t,\qquad
Z^{\rm aff}_{i,t}=V^{\rm aff}_{i,t}-\med_w(V^{\rm aff}_{\cdot,t})+m_t .
\end{aligned}
\label{eq:coordinate-affine}
\end{equation}
{\color{black}The gain $g_t$ is defined in Eq.~\eqref{eq:bandwidth}. The separate rank-plus-affine arm uses the weighted logistic coordinate of Eq.~\eqref{eq:kernel} rather than the standardised magnitude. It sets $V^{\rm ra}_{i,t}=m_t+c_t\Phi^{-1}(\operatorname{clip}(u_i(t),\epsilon,1-\epsilon))$, with machine epsilon $\epsilon$ for the coordinate dtype, and applies the same median translation.\par}

\begin{table}[!h]
\centering\small
\caption{Affine numerical-control comparisons. Panel (a) gives equal-dataset Energy and pinball skill with paired 95\% intervals; panel (b) gives dataset and seed Energy point skills. Positive values favour KQS.}
\label{tab:coordinate-horizons-app}
\vspace{2mm}
\textbf{(a) Aggregate horizon effects:}~\par\smallskip
\begin{tabular}{rcc}
\toprule
H & Energy & Pinball\\
\midrule
96 & $+0.026\ [-0.295,+0.373]$ & $+1.058\ [+0.512,+1.588]$\\
192 & $+0.424\ [+0.046,+0.880]$ & $+1.320\ [+0.649,+2.037]$\\
336 & $+0.819\ [+0.221,+1.568]$ & $+1.564\ [+0.772,+2.547]$\\
720 & $+1.203\ [+0.317,+2.081]$ & $+1.772\ [+0.844,+2.803]$\\
\bottomrule
\end{tabular}
\par\medskip
\textbf{(b) Dataset and seed effects:}~\par\smallskip
\begin{tabular}{lrrrr}
\toprule
Dataset & H96 & H192 & H336 & H720\\
\midrule
ETTh1 & $-0.081$ & $+0.295$ & $+0.775$ & $+2.085$\\
ETTh2 & $+0.997$ & $+1.743$ & $+2.989$ & $+2.802$\\
ETTm1 & $+0.147$ & $+0.757$ & $+0.756$ & $+2.050$\\
ETTm2 & $+0.0001$ & $+0.0001$ & $+0.0000$ & $+0.0001$\\
Electricity & $-0.420$ & $+0.554$ & $+0.847$ & $+0.314$\\
Exchange & $+0.314$ & $+0.432$ & $+1.440$ & $+2.778$\\
Traffic & $-0.752$ & $-0.390$ & $-0.257$ & $-0.399$\\
Weather & $+0.0023$ & $+0.0018$ & $-0.0014$ & $-0.0038$\\
\midrule
Seed 11 & $-0.035$ & $+0.383$ & $+0.556$ & $+0.839$\\
Seed 22 & $+0.202$ & $+0.364$ & $+0.790$ & $+1.505$\\
Seed 33 & $-0.093$ & $+0.522$ & $+1.104$ & $+1.260$\\
\bottomrule
\end{tabular}
\end{table}

\subsection{Information-matched full-quantile numerical control}
\label{app:fullquantile}
The full-quantile numerical control uses the same latent trajectory construction and mass parameterisation as KQS. Both models receive the same history and all nine carrier quantiles and share the temporal dictionary, initial tensors, training batches, objective, optimisation and final-update checkpoint rule, although their fitted coefficients and masses can differ. The comparison therefore changes the decoder construction, including the interpolation coordinate, while giving the numerical control the same marginal information.

We denote the ordered carrier anchors defined in Appendix~\ref{app:construction} by $a_{j,t}$, with $p_j=j/10$ and $\kappa_j=\Phi^{-1}(p_j)$ for $j=1,\ldots,9$. We define the unit-free numerical coordinate as
\begin{equation}
 \bar r_t=\sum_iw_i r_{i,t},\qquad
 s_t=\left\{\sum_iw_i(r_{i,t}-\bar r_t)^2+10^{-6}\right\}^{1/2},\qquad
 \tilde r_{i,t}=\frac{r_{i,t}-\bar r_t}{s_t}.
 \label{eq:fullquantile-standardise}
\end{equation}
After removing the latent ensemble's common location and scale, we map the resulting coordinates into forecast units with a spline through the normal-score knots. For $z\in\mathbb R$, we choose $j(z)=\operatorname{clip}(\#\{k:\kappa_k\le z\},1,8)$ and define
\begin{equation}
 B_t(z)=a_{j(z),t}
 +\frac{z-\kappa_{j(z)}}{\kappa_{j(z)+1}-\kappa_{j(z)}}
 \bigl(a_{j(z)+1,t}-a_{j(z),t}\bigr).
 \label{eq:fullquantile-spline}
\end{equation}
This construction satisfies $B_t(\kappa_j)=a_{j,t}$ at every anchor and continues the first or last segment linearly beyond the extreme knots without clipping $z$. Because the map is piecewise linear in normal-score space rather than probability space, it is not generally equal to $A_t(\Phi(z))$ between anchors or in the tails. These interpolation and tail differences form part of the tested decoder comparison.

We obtain the complete output as
\begin{equation}
 V^{\rm FQ}_{i,t}=B_t(\tilde r_{i,t}),\qquad
 Z^{\rm FQ}_{i,t}=V^{\rm FQ}_{i,t}-\operatorname{med}_{w}(V^{\rm FQ}_{\cdot,t})+m_t,
 \qquad Q_H^{\rm FQ}=\sum_iw_i\delta_{Z_i^{\rm FQ}}.
 \label{eq:fullquantile-law}
\end{equation}
The shared translation gives the same carrier-median guarantee as KQS, yielding a distribution over 64 complete paths with learned, generally unequal masses.

Algorithm~\ref{alg:fullquantile-forward} summarises the full-quantile forward pass, from the shared conditioner to the anchored weighted paths. The construction uses observed history and frozen carrier quantiles without using the future target.

\begin{algorithm}[!h]
\caption{Full-quantile numerical-control forward pass. }
\label{alg:fullquantile-forward}
\begin{algorithmic}[1] \vspace{1mm}
\State Observed history and frozen carrier quantile trajectories.
\State Map history and pooled carrier features into the conditioner state.
\State Emit coefficients $\alpha$ and logits $\ell$, then form $r$ and $w$ by Equation~\eqref{eq:latent}.
\State Compute $\bar r_t$, $s_t$ and $\tilde r_{i,t}$ by Equation~\eqref{eq:fullquantile-standardise}.
\State Apply the same median-preserving monotone envelope to the nine quantiles.
\State Set $\kappa_j=\Phi^{-1}(j/10)$ and locate each $\tilde r_{i,t}$ in the eight knot intervals.
\State Interpolate $V^{\rm FQ}_{i,t}=B_t(\tilde r_{i,t})$, continuing endpoint slopes outside the knots.
\State Subtract the inverse-CDF weighted median at each lead and add $q_{0.5,t}$.
\State Return the complete anchored paths and their unchanged masses $w$.
\end{algorithmic}
\end{algorithm}

 Both implementations allocate 632,692 parameters, including an inactive correction head retained in the shared implementation. KQS has 616,788 active parameters, whereas the exact full-quantile control has 614,800 because its 1,988-parameter head for $b_t$ is unused.  As a pre-specified sensitivity check, we also activate the matched gain head in the full-quantile control, using $B_t(g_t\tilde r_{i,t})$ with $g_t=b_t/0.08$ to restore 616,788 active parameters. Its H720 Energy effect is $+0.625\,\mathrm{points}$ with interval $[-0.106,+1.351]$, and its slope is $+0.265$ points per doubling with interval $[+0.108,+0.437]$. The positive horizon trend therefore remains when the scalar head is active, although the H720 comparison itself remains uncertain. This sensitivity analysis uses the same matched evaluation inventory as the primary comparison.

\begin{table}[!h]
\centering\small
\caption{Full-quantile numerical-control comparisons and additional H720 representation diagnostics. Panel (a) gives Energy skill with paired 95\% intervals and the trend per horizon doubling; panel (b) gives the reported H720 point skills. Positive values favour KQS.}
\label{tab:fullquantile-app}
\vspace{2mm}
\textbf{(a) Energy across horizons:}~\par\smallskip
\begin{tabular}{lc}
\toprule
Horizon & Energy skill (points)\\
\midrule
96  & $-0.322\ [-0.651,-0.006]$\\
192 & $-0.216\ [-0.635,+0.246]$\\
336 & $+0.099\ [-0.451,+0.874]$\\
720 & $+0.338\ [-0.354,+1.012]$\\
\midrule
Trend per doubling & $+0.239\ [+0.063,+0.417]$\\
\bottomrule
\end{tabular}
\par\medskip
\textbf{(b) H720 diagnostics:}~\par\smallskip
\begin{tabular}{lr}
\toprule
\textcolor{black}{Diagnostic} & \textcolor{black}{Skill [paired 95\% interval]}\\
\midrule
Full-quantile numerical control, pinball & \textcolor{black}{$+0.856\ [+0.379,+1.374]$}\\
Full-quantile numerical control with learned gain, Energy & \textcolor{black}{$+0.625\ [-0.106,+1.351]$}\\
Rank-plus-affine numerical control, Energy & \textcolor{black}{$-0.338\ [-0.748,+0.012]$}\\
\bottomrule
\end{tabular}
\end{table}

\subsection{Same-map Gaussian control}
\label{app:same-map}

\noindent\textbf{Coordinate construction:}~The same-map Gaussian control retains the repaired carrier map $A_t$ and median anchoring of KQS while changing the percentile assignment. We first standardise the latent ensemble using
\begin{equation}
\bar r_t=\sum_i w_i r_{i,t},\qquad
s_t=\left(\sum_i w_i(r_{i,t}-\bar r_t)^2+10^{-6}\right)^{1/2},\qquad
\widetilde r_{i,t}=\frac{r_{i,t}-\bar r_t}{s_t}.
\end{equation}
Using the gain $g_t$ from Eq.~\eqref{eq:bandwidth}, we obtain the Gaussian coordinates as
\begin{equation}
\color{black}u^{\rm G}_{i,t}=\Phi(g_t\widetilde r_{i,t}),
\end{equation}
where $\Phi$ is the standard normal cumulative distribution function. We then map these coordinates through the carrier and apply the common median translation to obtain
\begin{equation}
Z^{\rm G}_{i,t}=A_t(u^{\rm G}_{i,t})-\operatorname{med}_w\!\left[A_t(u^{\rm G}_{\cdot,t})\right]+m_t.
\end{equation}
KQS and the Gaussian control therefore share the carrier interpolation, temporal dictionary, active parameter count, initial tensors, training batches, optimiser settings and final-update checkpoint rule, while differing in how latent scenarios are assigned positions within the shared predictive distribution.

We specified the comparison before fitting the four horizons with seeds 11, 22 and 33. We scored the saved forecasts on the matched representation panel. The primary endpoint was the equal-dataset Energy slope with the paired horizon-vector bootstrap described in Section~\ref{sec:evaluation}.

\noindent\textbf{Marginal diagnostics:}~To characterise the marginal changes accompanying the same-map Gaussian comparison, we evaluate the distributions induced by both finite scenario laws. Exact median anchoring fixes their point forecasts, allowing pinball loss, marginal CRPS and the 80\% interval score to assess the remaining distributional differences.

\begin{table}[!h]
\centering\small
\caption{Same-map Gaussian-control comparisons. Panel (a) reports bounded-symmetric Energy skill and its horizon trend; panel (b) reports marginal skill. Brackets give paired 95\% intervals, and positive values favour KQS. Median MAE is equal up to floating-point roundoff at every horizon.}
\label{tab:gaussian-app}
\vspace{2mm}
\textbf{(a) Joint Energy effects:}~\par\smallskip
\begin{tabular}{lc}
\toprule
Horizon & Energy skill (points)\\
\midrule
96 & $+0.209\ [-0.079,+0.587]$\\
192 & $+0.353\ [+0.033,+0.775]$\\
336 & $+0.565\ [+0.278,+0.887]$\\
720 & $+0.869\ [+0.344,+1.406]$\\
\midrule
Slope per doubling & $+0.230\ [+0.097,+0.368]$\\
\bottomrule
\end{tabular}
\par\medskip
\textbf{(b) Marginal effects:}~\par\smallskip
\begin{tabular}{rccc}
\toprule
H & Pinball & Marginal CRPS & 80\% interval score\\
\midrule
96  & $+0.750\ [+0.374,+1.144]$ & $+0.900\ [+0.453,+1.356]$ & $+1.360\ [+0.507,+2.342]$\\
192 & $+0.848\ [+0.367,+1.359]$ & $+0.968\ [+0.452,+1.512]$ & $+1.466\ [+0.598,+2.578]$\\
336 & $+0.845\ [+0.419,+1.261]$ & $+0.973\ [+0.505,+1.413]$ & $+1.907\ [+0.961,+2.945]$\\
720 & $+1.195\ [+0.564,+1.821]$ & $+1.308\ [+0.629,+1.967]$ & $+2.627\ [+1.095,+4.139]$\\
\bottomrule
\end{tabular}
\end{table}

\subsection{Dataset and leave-one-out slope robustness}
\label{app:slope-robustness}
For dataset $d$, we define $s_{d,h}$ as KQS-versus-full-quantile-control Energy skill after averaging the three seeds' losses within dataset and horizon. Setting $x_h=\log_2h$ on $h\in\{96,192,336,720\}$, we compute
\begin{equation}
 \widehat\beta_d=\frac{\sum_h(x_h-\bar x)(s_{d,h}-\bar s_d)}{\sum_h(x_h-\bar x)^2},\qquad
 \widehat\beta=\frac18\sum_d\widehat\beta_d,\qquad
 \widehat\beta_{-d}=\frac17\sum_{e\ne d}\widehat\beta_e.
 \label{eq:dataset-slopes}
\end{equation}
The slopes measure skill-point change per horizon doubling, and the balanced four-horizon design makes $\widehat\beta$ equal to the common slope in a regression with dataset-specific intercepts. We estimate uncertainty with the existing 10,000-draw paired dataset bootstrap, retaining each resampled dataset's full horizon vector. To assess dependence on individual datasets, Table~\ref{tab:fullquantile-slopes} supplements this analysis with descriptive leave-one-dataset-out diagnostics computed from the same frozen scores, without refitting any forecasting model.

\begin{table}[!h]
\centering\small
\caption{KQS-versus-full-quantile-control Energy slopes, in points per horizon doubling. The last column omits the named dataset. Leave-one-out values are dependent point estimates, not confidence bounds. Extra digits retain the signs of numerically small effects.}
\label{tab:fullquantile-slopes}
\vspace{2mm}
\begin{tabular}{lrr}
\toprule
Dataset & Individual $\widehat\beta_d$ & Leave-one-out $\widehat\beta_{-d}$\\
\midrule
ETTh1 & $+0.338949$ & $+0.224977$\\
ETTh2 & $+0.593582$ & $+0.188601$\\
ETTm1 & $+0.474042$ & $+0.205678$\\
ETTm2 & $-0.000006$ & $+0.273399$\\
Electricity & $+0.053002$ & $+0.265826$\\
Traffic & $-0.070428$ & $+0.283459$\\
Weather & $+0.000273$ & $+0.273359$\\
Exchange & $+0.524374$ & $+0.198488$\\
\midrule
All datasets & $+0.239223$ & Not applicable\\
\bottomrule
\end{tabular}
\end{table}

All eight leave-one-dataset-out estimates remain positive, so the aggregate positive slope does not depend on retaining any one dataset. The individual effects nevertheless vary: six slopes are positive, with Weather very close to zero, while Traffic is negative and ETTm2 is numerically near zero on the negative side.

\section{System-level and temporal comparisons}
\label{app:system-comparisons}

{\color{black}Table~\ref{tab:system-horizons-app} compares complete systems, Table~\ref{tab:breadth-app} gives dataset effects and Table~\ref{tab:coupling-app} fixes marginals. Appendix~\ref{app:review-evidence} separates the two 1,480-case inventories and gives absolute losses for the external interfaces.\par}

\subsection{Horizon sweeps and temporal controls}
\label{app:horizons}
\label{app:coupling}

\noindent\textbf{Horizon sweep:}~The system sweep evaluates separately trained KQS heads at $H\in\{12,24,48,72,96,192,336,720\}$. For the numerical references, horizons below H96 use restrictions of the H96 forecasts, while longer horizons use the corresponding terminal forecasts. The KQS forecasts therefore come from horizon-specific models rather than restrictions of one H720 KQS law, and this sweep is separate from the four-horizon, 740-case matched-representation study.

\begin{table}[!h]
\centering\small
\caption{Energy skill of KQS over carrier-conditioned numerical scenario decoders.}
\label{tab:system-horizons-app}
\vspace{2mm}
\begin{tabular}{rcc}
\toprule
H & Global-DCT & Suffix-DCT\\
\midrule
12  & $+3.02\ [+0.80,+4.92]$ & $+2.59\ [-0.08,+4.98]$\\
24  & $+1.60\ [-0.39,+3.13]$ & $+1.25\ [-0.96,+3.02]$\\
48  & $+1.59\ [+0.48,+2.52]$ & $+0.44\ [-1.26,+1.70]$\\
72  & $+2.29\ [+1.52,+3.08]$ & $-0.12\ [-1.64,+1.11]$\\
96  & $+3.78\ [+2.64,+4.92]$ & $-0.11\ [-1.32,+0.98]$\\
192 & $+6.77\ [+4.61,+8.40]$ & $+0.52\ [-0.45,+1.56]$\\
336 & $+9.80\ [+6.70,+12.11]$ & $+1.07\ [+0.37,+1.90]$\\
720 & $+11.51\ [+6.22,+15.85]$ & $+1.74\ [+0.84,+2.57]$\\
\bottomrule
\end{tabular}
\end{table}

\begin{table}[!h]
\centering\small
\caption{Dataset-wise Energy skill over the Global-DCT decoder for horizon-specific models.}
\label{tab:breadth-app}
\vspace{2mm}
\begin{tabular}{lrrrr}
\toprule
Dataset & H96 & H192 & H336 & H720\\
\midrule
ETTh1 & $+3.32$ & $+8.03$ & $+12.06$ & $+17.05$\\
ETTh2 & $+3.68$ & $+8.68$ & $+11.10$ & $+13.05$\\
ETTm1 & $+4.17$ & $+7.88$ & $+10.83$ & $+15.08$\\
ETTm2 & $+0.65$ & $+4.75$ & $+7.32$ & $+12.27$\\
Electricity & $+2.99$ & $+6.84$ & $+10.42$ & $+0.00$\\
Traffic & $+4.79$ & $+9.43$ & $+12.89$ & $+16.46$\\
Weather & $+6.89$ & $+0.11$ & $+0.22$ & $+0.00$\\
Exchange & $+3.73$ & $+8.44$ & $+13.55$ & $+18.20$\\
\bottomrule
\end{tabular}
\end{table}

{\color{black}\noindent\textbf{Common-rank control.} For each midpoint $(j-\tfrac12)/64$, take the first original whole path whose cumulative mass in atom-index order reaches that midpoint. A path can be selected more than once. At each lead, assigning the $j$th sorted value to the $j$th selected path in a stable sort gives a permutation of all 64 values. The persistent control uses the same rank at every lead. Each scenario has mass $1/64$. Table~\ref{tab:coupling-app} distinguishes fitted and raw carrier grids. Appendix~\ref{app:review-evidence} gives the separate comparison against a learned Gaussian ordering.\par}

\begin{table}[!h]
\centering\small
\caption{Identical-marginal H720 comparisons against persistent common-rank coupling. The learned template selects whole paths by cumulative mass in atom-index order and assigns shared values by stable lead-wise ranks. The persistent template keeps each rank fixed. Both use identical numerical values and masses at each lead. Positive bounded-symmetric skill favours the learned temporal template, with brackets giving paired 95\% intervals.}
\label{tab:coupling-app}
\vspace{2mm}
\begin{tabular}{lcc}
\toprule
Marginal values & Energy & Variogram\\
\midrule
Fitted KQS law & $+3.580\ [+1.823,+5.218]$ & $+5.469\ [+2.143,+9.664]$\\
Carrier quantile grid & $+3.617\ [+1.845,+5.271]$ & $+7.580\ [+2.606,+14.628]$\\
\bottomrule
\end{tabular}
\end{table}

\subsection{External reference interfaces}
\label{app:external}

\noindent\textbf{Carrier-conditioned adapters:}~The TimeMCL and TACTiS-2 adapters place these methods within the frozen-carrier forecasting interface used for system-level evaluation. The TimeMCL adapter uses pooled history and carrier features to condition numerical residual trajectories, then maps those trajectories back using carrier centre and scale. For TACTiS-2, we fit the official temporal model to histories and training futures and use its sampled lead-wise ranks to arrange a fixed TimesFM marginal grid at inference. This adapter retains the sampled ordering while replacing the model's learned numerical sample values with carrier values.

TimeMCL uses the pinned official class from commit \texttt{666840a}, with 160 conditioning features and 64 H720 hypotheses, trained using AdamW with a 50-update warmup followed by cosine decay from $3\times10^{-4}$ to $3\times10^{-5}$. The TACTiS-2 adapter uses a univariate model from official commit \texttt{19df68b} and Adam at $10^{-3}$ with weight decay $10^{-8}$. Its first stage has 12,709 parameters, increasing to 47,686 after the copula is introduced, of which 34,977 are optimised in stage two. Both archived external recipes use a common deterministic schedule drawn from 36 eligible training domains, whereas KQS uses its designated fitting cache. Despite these training differences, evaluation cases and carrier inputs are aligned across the reported system-level comparisons.

{\color{black}The two carrier adapters and native Toto reuse archived forecasts aligned by case identifier. Both adapters export uniform masses. The single distinct archived TACTiS-2 law is paired with the three KQS seeds. Table~\ref{tab:adapter-protocol} describes these interfaces. The separate official-core TimePrism runs and short-horizon refits are detailed in Appendix~\ref{app:review-evidence}.\par}

{\color{black}\noindent\textbf{Native sampler.}~The Toto row provides additional system-level evidence from \texttt{Datadog/\allowbreak Toto-\allowbreak Open-\allowbreak Base-\allowbreak 1.0}, checkpoint revision \texttt{0411ceb}, using the official sampler at source commit \texttt{44ea4e8}, 64 trajectories and sampling seeds 11, 22 and 33. The comparison retains the same external context-512, H720 cases, but the sampler uses its native numerical values rather than the TimesFM value map.\par}

\begin{table}[!h]
\centering\small
\caption{H720 reference interfaces and Energy comparisons. Panel (a) describes the carrier adapters; parameters exclude the frozen carrier, with KQS counting active forecasting parameters and TACTiS-2 counting the total after stage two. All methods in panel (a) use 64 complete paths and the same 1,480 context-512 external cases. Panel (b) gives bounded-symmetric Energy skill with paired 95\% intervals for the adapters and the Toto native sampler. Positive values favour KQS.}
\label{tab:adapter-protocol}
\vspace{2mm}
\textbf{(a) Carrier-adapter protocols}~\par\smallskip
\begin{tabular}{ll}
\toprule
Method and protocol field & Specification\\
\midrule
\multicolumn{2}{@{}l}{\textbf{KQS}}\\
Carrier inputs & History and 0.1/0.5/0.9 pooled features, all nine quantiles at decoder\\
Training data & 3,334-case fitting cache\\
$K$ & 64\\
Parameters & 616,788 active\\
Selection / fitting & Validation-selected design, final update 1,000\\
Evaluation alignment & Exact cases, three fitted seeds\\
\midrule
\multicolumn{2}{@{}l}{\textbf{TimeMCL adapter}}\\
Carrier inputs & Same pooled feature types, carrier centre/scale at output\\
Training data & Frozen 36-domain training schedule\\
$K$ & 64\\
Parameters & 9,374,680\\
Selection / fitting & Relaxed winner-takes-all, final update 1,000\\
Evaluation alignment & Exact cases, three fitted seeds\\
\midrule
\multicolumn{2}{@{}l}{\textbf{TACTiS-2 adapter}}\\
Carrier inputs & History in model, nine-quantile carrier grid at output\\
Training data & Same 36-domain schedule as TimeMCL\\
$K$ & 64\\
Parameters & 47,686 total\\
Selection / fitting & 500 marginal then 500 copula updates\\
Evaluation alignment & Exact cases, one distinct archived law\\
\bottomrule
\end{tabular}
\par\medskip
\textbf{(b) Energy comparisons}~\par\smallskip
\begin{tabular}{lc}
\toprule
Reference / interface & Energy\\
\midrule
TimeMCL carrier-conditioned adapter & $+3.95\ [+2.15,+5.45]$\\
TACTiS-2 carrier-conditioned adapter & $+4.20\ [+2.18,+5.96]$\\
Toto 1.0 native sampler & $+95.43\ [+50.01,+137.37]$\\
\bottomrule
\end{tabular}
\end{table}

\clearpage
\begingroup
\color{black}
\section{Temporal Coupling and Additional Evaluation}
\label{app:review-evidence}

\subsection{Applying two orderings to the same values}
For the 740 matched cases and seeds 11, 22 and 33, we took the stable lead-wise order of each frozen model's 64 original numerical paths. For either ordering, we assigned the same sorted values $A_t((j-\tfrac12)/64)$ and masses $1/64$ at lead $t$. We verified exact equality of the sorted values and masses for every case and lead. The same path index links the assigned values through time. Energy scores the whole vector. Variogram scores errors in expected increments at the registered lags. Only the temporal ordering differs.

\begin{center}
\begin{tabular}{llcc}
\toprule
Cases & Horizon or slope & Energy & Variogram\\
\midrule
740 & H96  & $+0.002\ [-0.041,+0.043]$ & $+0.233\ [-0.070,+0.597]$\\
    & H192 & $-0.002\ [-0.054,+0.042]$ & $+0.094\ [-0.046,+0.266]$\\
    & H336 & $+0.006\ [-0.059,+0.054]$ & $+0.183\ [+0.053,+0.342]$\\
    & H720 & $-0.007\ [-0.112,+0.088]$ & $+0.168\ [+0.051,+0.299]$\\
    & Per doubling & $-0.002\ [-0.045,+0.037]$ & $-0.012\ [-0.108,+0.097]$\\
\midrule
1,480 & H96  & $+0.014\ [-0.035,+0.055]$ & $+0.342\ [+0.039,+0.700]$\\
      & H720 & $+0.050\ [-0.012,+0.113]$ & $+0.110\ [+0.020,+0.217]$\\
\bottomrule
\end{tabular}
\end{center}
Entries are KQS versus Gaussian ordering in skill points with paired pointwise 95\% dataset-bootstrap intervals. The panels use different archived cases from the same eight datasets. On the 740 cases, all eight H720 Variogram effects favour KQS. Grouping the four ETT datasets as one family gives $+0.139\,[+0.018,+0.279]$. On the 1,480 cases the family-grouped interval includes zero. The original fits give a smaller Variogram advantage at H720 than H96 on that panel, with a difference of $-0.232\,[-0.499,-0.005]$. The evidence thus supports an increment-sensitive H720 improvement on the original checkpoints, without a growing ordering-only advantage. Using the whole-path resampling rule of Appendix~\ref{app:coupling} on the 740 cases gives H720 Energy $-0.079\,[-0.207,+0.004]$ and Variogram $+0.195\,[+0.058,+0.350]$.

\paragraph{Crossing values and orderings.}
We next used the 64 midpoint quantiles of each \emph{fitted} marginal instead of the raw carrier grid, crossing both choices of values with both orderings at equal mass. Substituting KQS values for Gaussian values improved H720 Energy by $+0.932\,[+0.340,+1.531]$ under KQS ordering and $+0.929\,[+0.348,+1.526]$ under Gaussian ordering. Substituting KQS ordering while retaining KQS values gave $-0.008\,[-0.112,+0.086]$. Retaining Gaussian values gave $-0.011\,[-0.104,+0.075]$. These comparisons locate the Energy advantage in the fitted values in this equal-mass experiment. They do not decompose the original unequal-mass effect arithmetically.

\paragraph{A history-based alternative.}
\citet{baron_correlated_2025} draw Gaussian paths with correlation $\rho^{|s-t|}$ and map them through a normal CDF and forecast quantile functions. Their learned extension fits either $\rho$ alone or $\rho$ and a diagonal mixing coefficient, using a sample Variogram loss. KQS instead learns complete paths and their masses with Eq.~\eqref{eq:loss}, so any event has an explicit probability given by a finite sum of the masses and the weighted median is exactly anchored. In a discrete-grid adaptation of their \emph{empirical} history-based rule, we scored 20 random ordering sets per case separately and averaged the scores. Relative to empirical AR(1), KQS ordering's Energy skill was $-0.381\,[-0.807,-0.060]$ at H96 and $+0.018\,[-0.313,+0.356]$ at H720. The latter Variogram contrast was $-0.857\,[-20.215,+21.088]$. The learned copula variants were not evaluated.

\subsection{Bandwidth, Scenario Masses and Median Anchoring}
At H96 the seed-specific median bandwidth factors ranged from 0.0216 to 0.0228, and at H720 from 0.0208 to 0.0214. H720 coordinates typically lay 0.44--0.46 percentile points from their weighted midpoint ranks. Median 80\% widths were 99.7--99.8\% of the carrier width. Holding latents and weights fixed and setting the factor to 0.32 increased the deviation to 2.46--2.47 percentile points and reduced relative width to 85.6--85.9\%. The fraction of adjacent coordinate gaps smaller than one tenth of uniform midpoint spacing rose from 4.8--5.1\% to 9.6--9.7\%. Energy skill of the 0.32 setting relative to fitted bandwidth was $-0.786\,[-1.300,-0.274]$ points.

\begin{center}
\begin{tabular}{lccc}
\toprule
H720 comparison arm & Energy & Variogram & Pinball\\
\midrule
Uniform masses & $+0.022\ [-0.169,+0.210]$ & $+0.051\ [-0.004,+0.121]$ & $+0.111\ [-0.060,+0.283]$\\
Fixed bandwidth 0.08 & $+0.060\ [-0.005,+0.134]$ & $+0.296\ [+0.090,+0.534]$ & $+0.050\ [+0.019,+0.085]$\\
Range 0.04--0.16 & $-0.009\ [-0.042,+0.025]$ & $+0.182\ [+0.050,+0.353]$ & $+0.004\ [-0.012,+0.021]$\\
\bottomrule
\end{tabular}
\end{center}
Positive skill favours the original adaptive specification. Each variant and its adaptive control were refitted from the same initial tensors and minibatches for three seeds. Uniform masses were used both inside the ranking kernel and in the output law.

At each lead, translation preserves every pairwise separation of the numerical atoms. Across the most asymmetric quarter of carrier marginals, the H720 median absolute shift was 0.47--0.49\% of the 80\% carrier width on Exchange and 0.35--0.37\% on Traffic. Nonmedian deciles can therefore move relative to the carrier without crossing. Adding an explicit penalty towards the eight nonmedian deciles improved alignment by $+0.924\,[+0.468,+1.416]$ points, with an Energy cost of $-0.037\,[-0.067,-0.012]$ skill for the penalised model. Pinball and calibration differences were unresolved.

\paragraph{Cost and approximation.}
On an RTX A5000 with float32, batch eight, H720 and 96-lead blocks, the coordinate kernel took median times of 1.60, 4.93 and 18.64 ms at 64, 128 and 256 paths. Peak extra allocations were respectively 38.9, 153.4 and 608.7 MB. Pair work scales as $K^2H$ and block workspace as $BK^2L$ for batch $B$ and block length $L$. At 1,024 paths the pair count is 256 times that at 64. This is an operation count, not a measured latency or an accuracy result.

For the translation and minimum-gap bounds see Appendix~\ref{app:approx-proof}. For the median in Eq.~\eqref{eq:law} and the quantiles in Eq.~\eqref{eq:training-pinball}, a stable sort and cumulative masses select a lower inverse-CDF index. Backpropagation gathers the selected numerical value, including the median subtraction. It does not differentiate the discrete index with respect to the masses. The mixture coordinates and the weighted Energy and CRPS terms still transmit mass gradients.

\subsection{Absolute losses, published benchmarks and sensitivity}
Tables~\ref{tab:absolute-representation-energy} and~\ref{tab:absolute-representation-pinball} give the absolute matched losses, and Table~\ref{tab:absolute-external-energy} gives native, adapted and official-core system results on their common external cases. Near-constant histories can reach the $10^{-6}$ scale floor. One such case accounts for 99.997\% of the matched ETTm2 Energy sum, and two account for 99.81\% in Weather. On the numerical-system panel, the largest cases account for 99.999\% of Electricity's Energy sum and 99.28\% of Weather's. Their large shared losses explain the rounded near-zero skills in Tables~\ref{tab:coordinate-horizons-app} and~\ref{tab:breadth-app}. All primary scores retain these cases, with skill computed within dataset before equal-dataset averaging.

The original 3,334 fitting windows cover 30 domains, with 192 validation windows from six other domains. Exact normalised matches with fitting records were constant-zero windows. This check does not establish source-level separation, exclude partial overlaps or rule out carrier pretraining exposure. Removing 400 fitting windows with imputed targets also removes 16 whose interpolated histories used a later knot. Matched refits on the remaining 2,934 windows gave a H720 Gaussian Energy gain of $+0.438\,[+0.028,+0.863]$ on the 740 cases, with slope $+0.055\,[-0.013,+0.129]$ per doubling. On the second 1,480 cases, the original fitted-law H720 estimates were $+0.387\,[-0.082,+0.907]$ against Gaussian and $+0.118\,[-0.481,+0.723]$ against full-quantile. These are checks on previously evaluated datasets, not new-family confirmation. Appendix~\ref{app:experimental-protocol} gives the evaluation split.

\paragraph{A published finite-scenario reference.}
We evaluated the official TimePrism core with its DLinear encoder \citep{dai_scenarios_2026}, fitting one model per dataset with three seeds. On identical H720 targets, KQS improved Energy on all eight datasets against 64-path TimePrism by $+41.85\,[+23.26,+62.53]$ points and against 625-path TimePrism by $+30.55\,[+17.89,+43.01]$. The ordinary mean within-dataset Energy reductions were 32.39\% and 25.40\%. Seed-averaged Energy favoured KQS on 1,430 and 1,402 of the 1,480 cases, respectively. Excluding the nine scale-floor histories as a sensitivity retained both eight-dataset wins. Relative to 64-path TimePrism, Variogram improved by $+78.03\,[+30.50,+126.34]$, whereas path-functional CRPS was unresolved at $+7.46\,[-15.35,+32.29]$. The models use different inputs and training recipes. Native Toto samples autoregressively with its own numerical forecasts. The TimeMCL and TACTiS-2 results are carrier-conditioned adapters as specified in Appendix~\ref{app:external}.

Table~\ref{tab:absolute-published-crps} answers a different question using the released Electricity and Exchange partitions, rolling test windows, contexts of 24 and 30 respectively, and TimePrism's published marginal weighted CRPS. The new fits use the same pre-test candidate windows with their respective training recipes. The published checkpoint was unavailable, so we show the paper's reported results separately. TimePrism leads on both short-horizon tasks. On Exchange its released scaler gave 3.9754, with one narrow history dominating. Post-score sensitivities using mean-absolute scaling and a standard-deviation floor gave 1.6095 and 0.5711. We report the strongest refit and retain all 40 cases. Published cross-channel distortion is a separate multivariate endpoint.


\begin{table}[!t]
\color{black}\centering\small
\setlength{\tabcolsep}{4pt}
\caption{\color{black}Absolute Energy loss on the 740-case matched representation panel. Each entry averages the cases within a dataset and the three saved fitted seeds. Values are on the original history-normalised scale. Lower values are better. A few ETTm2 and Weather histories at the $10^{-6}$ scale floor account for the largest losses.}
\label{tab:absolute-representation-energy}
\vspace{2mm}
\begin{tabular}{rlrrrrr}
\toprule
Horizon & Dataset & Cases & KQS & Same-map Gaussian & Full-quantile & Affine \\
\midrule
96 & ETTh1 & 28 & 0.545452 & 0.546445 & 0.545189 & 0.545009 \\
 & ETTh2 & 28 & 0.625510 & 0.634016 & 0.627842 & 0.631778 \\
 & ETTm1 & 28 & 0.647489 & 0.648987 & 0.644524 & 0.648439 \\
 & ETTm2 & 28 & 15878.405821 & 15878.408983 & 15878.410235 & 15878.418887 \\
 & Electricity & 256 & 0.301684 & 0.300800 & 0.298606 & 0.300418 \\
 & Traffic & 256 & 0.289548 & 0.288832 & 0.286553 & 0.287379 \\
 & Weather & 84 & 211.405771 & 211.405960 & 211.402437 & 211.410555 \\
 & Exchange & 32 & 0.727622 & 0.730925 & 0.724918 & 0.729913 \\
\midrule
192 & ETTh1 & 28 & 0.580434 & 0.584573 & 0.582175 & 0.582149 \\
 & ETTh2 & 28 & 0.689074 & 0.700200 & 0.696027 & 0.701190 \\
 & ETTm1 & 28 & 0.663645 & 0.663950 & 0.661226 & 0.668687 \\
 & ETTm2 & 28 & 15878.443699 & 15878.449391 & 15878.447238 & 15878.456050 \\
 & Electricity & 256 & 0.327976 & 0.327423 & 0.324665 & 0.329799 \\
 & Traffic & 256 & 0.304300 & 0.304676 & 0.301220 & 0.303116 \\
 & Weather & 84 & 298.868117 & 298.872315 & 298.865134 & 298.873645 \\
 & Exchange & 32 & 1.203046 & 1.209210 & 1.195481 & 1.208252 \\
\midrule
336 & ETTh1 & 28 & 0.623565 & 0.626764 & 0.624357 & 0.628417 \\
 & ETTh2 & 28 & 0.709365 & 0.719925 & 0.727307 & 0.730887 \\
 & ETTm1 & 28 & 0.678677 & 0.683549 & 0.677213 & 0.683829 \\
 & ETTm2 & 28 & 21305.334333 & 21305.338513 & 21305.333340 & 21305.343396 \\
 & Electricity & 256 & 0.329828 & 0.332226 & 0.327990 & 0.332635 \\
 & Traffic & 256 & 0.334959 & 0.336374 & 0.331533 & 0.334100 \\
 & Weather & 84 & 226.207523 & 226.207579 & 226.208927 & 226.204302 \\
 & Exchange & 32 & 1.468427 & 1.478269 & 1.467935 & 1.489720 \\
\midrule
720 & ETTh1 & 28 & 0.639179 & 0.646339 & 0.645936 & 0.652647 \\
 & ETTh2 & 28 & 0.808480 & 0.820439 & 0.823486 & 0.831455 \\
 & ETTm1 & 28 & 0.706952 & 0.718672 & 0.713815 & 0.721593 \\
 & ETTm2 & 28 & 22099.965878 & 22099.969691 & 22099.969760 & 22099.981574 \\
 & Electricity & 256 & 0.416175 & 0.417071 & 0.412121 & 0.417485 \\
 & Traffic & 256 & 0.371316 & 0.372912 & 0.366691 & 0.369839 \\
 & Weather & 84 & 741.087807 & 741.070679 & 741.079428 & 741.059599 \\
 & Exchange & 32 & 2.202783 & 2.249155 & 2.226725 & 2.264836 \\
\bottomrule
\end{tabular}
\end{table}

\begin{table}[!t]
\color{black}\centering\small
\setlength{\tabcolsep}{4pt}
\caption{\color{black}Absolute Pinball loss on the 740-case matched representation panel. Each entry averages the cases within a dataset and the three saved fitted seeds. Values are on the original history-normalised scale. Lower values are better. A few ETTm2 and Weather histories at the $10^{-6}$ scale floor account for the largest losses.}
\label{tab:absolute-representation-pinball}
\vspace{2mm}
\begin{tabular}{rlrrrrr}
\toprule
Horizon & Dataset & Cases & KQS & Same-map Gaussian & Full-quantile & Affine \\
\midrule
96 & ETTh1 & 28 & 0.219387 & 0.221751 & 0.220643 & 0.221821 \\
 & ETTh2 & 28 & 0.260721 & 0.265103 & 0.263355 & 0.266851 \\
 & ETTm1 & 28 & 0.262120 & 0.264365 & 0.263091 & 0.266259 \\
 & ETTm2 & 28 & 810.458663 & 810.461552 & 810.460630 & 810.465153 \\
 & Electricity & 256 & 0.119039 & 0.119532 & 0.118945 & 0.119746 \\
 & Traffic & 256 & 0.074447 & 0.075429 & 0.074958 & 0.075742 \\
 & Weather & 84 & 18.885769 & 18.886960 & 18.886512 & 18.889195 \\
 & Exchange & 32 & 0.331786 & 0.334046 & 0.331906 & 0.335565 \\
\midrule
192 & ETTh1 & 28 & 0.236803 & 0.240407 & 0.239001 & 0.240332 \\
 & ETTh2 & 28 & 0.290646 & 0.296809 & 0.294993 & 0.300219 \\
 & ETTm1 & 28 & 0.266386 & 0.268830 & 0.268041 & 0.271335 \\
 & ETTm2 & 28 & 810.473036 & 810.477553 & 810.474667 & 810.480482 \\
 & Electricity & 256 & 0.132424 & 0.133128 & 0.132509 & 0.134396 \\
 & Traffic & 256 & 0.077494 & 0.078582 & 0.078096 & 0.078828 \\
 & Weather & 84 & 18.957712 & 18.959269 & 18.958634 & 18.960897 \\
 & Exchange & 32 & 0.546037 & 0.547859 & 0.546707 & 0.550408 \\
\midrule
336 & ETTh1 & 28 & 0.249596 & 0.252745 & 0.251307 & 0.253742 \\
 & ETTh2 & 28 & 0.294561 & 0.300002 & 0.301956 & 0.308521 \\
 & ETTm1 & 28 & 0.277474 & 0.280538 & 0.279766 & 0.282186 \\
 & ETTm2 & 28 & 1420.473309 & 1420.476118 & 1420.474601 & 1420.479615 \\
 & Electricity & 256 & 0.129551 & 0.130793 & 0.130110 & 0.131464 \\
 & Traffic & 256 & 0.084451 & 0.085472 & 0.085041 & 0.085747 \\
 & Weather & 84 & 11.013772 & 11.014207 & 11.015443 & 11.015742 \\
 & Exchange & 32 & 0.672889 & 0.675679 & 0.675110 & 0.683360 \\
\midrule
720 & ETTh1 & 28 & 0.259799 & 0.264371 & 0.262932 & 0.265644 \\
 & ETTh2 & 28 & 0.326443 & 0.334544 & 0.333616 & 0.341665 \\
 & ETTm1 & 28 & 0.286440 & 0.292971 & 0.290836 & 0.292875 \\
 & ETTm2 & 28 & 1537.713559 & 1537.719000 & 1537.716610 & 1537.723195 \\
 & Electricity & 256 & 0.160955 & 0.161800 & 0.161644 & 0.163047 \\
 & Traffic & 256 & 0.094632 & 0.095530 & 0.095049 & 0.095814 \\
 & Weather & 84 & 39.315850 & 39.312126 & 39.314668 & 39.312434 \\
 & Exchange & 32 & 1.006934 & 1.023738 & 1.017951 & 1.033940 \\
\bottomrule
\end{tabular}
\end{table}

\begin{table}[!t]
\color{black}\centering\small
\setlength{\tabcolsep}{2.5pt}
\caption{\color{black}Absolute H720 Energy on the 1,480-case external system panel. Each entry averages cases within a dataset and the available fitted seeds. TimePrism uses the released core with 64 or 625 paths. Toto uses its native sampler, and TimeMCL and TACTiS-2 use the carrier adapters. TACTiS-2 uses one distinct archived law. Lower values are better.}
\label{tab:absolute-external-energy}
\vspace{2mm}
\begin{tabular}{lrrrrrrr}
\toprule
Dataset & Cases & KQS & TimePrism 64 & TimePrism 625 & Toto 1.0 & TimeMCL & TACTiS-2 \\
\midrule
ETTh1 & 56 & 0.703003 & 0.801721 & 0.766354 & 1.789925 & 0.741722 & 0.756477 \\
ETTh2 & 56 & 1.086406 & 1.725138 & 1.816723 & 7.705934 & 1.148308 & 1.150175 \\
ETTm1 & 56 & 0.699775 & 0.817719 & 0.836926 & 2.454755 & 0.736603 & 0.745655 \\
ETTm2 & 56 & 0.958584 & 1.556911 & 1.609125 & 16.127869 & 1.000400 & 0.995194 \\
Electricity & 512 & 57451.721206 & 131048.851369 & 97448.131204 & 57453.397134 & 57451.738866 & 57451.743262 \\
Traffic & 512 & 0.390605 & 0.531990 & 0.504756 & 3.139887 & 0.418312 & 0.418144 \\
Weather & 168 & 1182986.206416 & 1323325.329771 & 1229197.272779 & 1182999.565626 & 1182986.238617 & 1182986.222966 \\
Exchange & 64 & 2.101955 & 5.772698 & 3.023324 & 4.968990 & 2.196968 & 2.180157 \\
\bottomrule
\end{tabular}
\end{table}

\begin{table}[!t]
\color{black}\centering\small
\setlength{\tabcolsep}{4pt}
\caption{\color{black}Absolute weighted CRPS on the published rolling test windows using TimePrism's scorer. The refits used the same observed histories before each origin. The Exchange comparison uses the TimePrism refit with a standard deviation floor. The last column reports the values from the original paper. Lower values are better.}
\label{tab:absolute-published-crps}
\vspace{2mm}
\begin{tabular}{lrrrrr}
\toprule
Dataset & Horizon & Cases & KQS & TimePrism refit & TimePrism paper \\
\midrule
Electricity & 24 & 2590 & 0.3911 & 0.2798 & 0.133 \\
Exchange & 30 & 40 & 0.5815 & 0.5711 & 0.468 \\
\bottomrule
\end{tabular}
\end{table}

{\color{black}
\begin{table}[!h]
\centering\small
\caption{Absolute calibration $L_1$ diagnostics. H128 computes coverage within domain using the observed-target mask. The paired interval for the mean single-seed KQS difference relative to TimesFM is based on a domain bootstrap. H720 computes coverage within each case over leads on the 740-case matched panel. The H128 and H720 absolute values use different aggregation rules.}
\label{tab:review-calibration}
\vspace{2mm}
\begin{tabular}{lrrr}
\toprule
Panel and aggregation & KQS & TimesFM & Same-map Gaussian \\
\midrule
H128 mean of single-seed errors & 0.039380 & 0.039035 & -- \\
H128 pooled coverage across seeds & 0.039371 & -- & -- \\
H720 casewise errors & 0.168725 & 0.168199 & 0.168205 \\
\bottomrule
\end{tabular}
\smallskip\par
H128 paired KQS minus TimesFM error is $+0.000345\,[-0.000289,+0.001166]$ (95\% interval).
\end{table}
\par}

\endgroup
\end{document}